\documentclass{article}

\usepackage[preprint]{neurips_2026}

\usepackage[utf8]{inputenc} 
\usepackage[T1]{fontenc}    
\usepackage{hyperref}       
\usepackage{url}            
\usepackage{booktabs}       
\usepackage{amsfonts}       
\usepackage{nicefrac}       
\usepackage{microtype}      
\usepackage{xcolor}         
\usepackage{amssymb}
\usepackage{amsmath}
\usepackage{graphicx}
\usepackage{multicol}
\usepackage{multirow}
\usepackage{listings}
\definecolor{listingbg}{HTML}{F7F8FA}
\definecolor{listingrule}{HTML}{C8D1DC}
\definecolor{listingtext}{HTML}{20262E}
\usepackage{float}

\title{MobSys1-Bench: Benchmarking Decision Models for Next-Location Prediction}

\author{%
  Ciro Beneduce\textsuperscript{1,2}\qquad
  Bruno Lepri\textsuperscript{1}\qquad
  Massimiliano Luca\textsuperscript{1}\\
  \textsuperscript{1}Bruno Kessler Foundation, Trento, Italy\\
  \textsuperscript{2}University of Trento, Trento, Italy\\
  \texttt{cbeneduce@fbk.eu, lepri@fbk.eu, mluca@fbk.eu}
}

\begin{document}

\maketitle

\begin{abstract}

Next-location prediction is usually addressed by sequence models trained for one city or by large language models (LLMs) that generate the answer token by token. System One decision models offer a third route. Given a state and a finite set of keyed options, they return a probability for every option in a single forward pass, which suits the choice step of a predictor that first retrieves candidate places and then picks one. No benchmark yet measures how well they make this choice. We introduce MobSys1-Bench, 54,177 decisions built from Foursquare check-ins in New York and Tokyo (MobSys1-Semantic) and YJMob100K grid trajectories (MobSys1-Geo). Each decision offers K places retrieved from four sources estimated on training data only, plus a "new or unseen place" option that is correct whenever retrieval misses the true destination. We evaluate 17 decision models zero-shot against seven untrained heuristics. With K = 20, the best models rank the true place first in 42.9\% (MobSys1-Semantic) and 63.1\% (MobSys1-Geo) of the decisions where it is an option, ahead of every heuristic, especially on moves that do not follow from the current place. They rarely abstain, picking the unseen option in at most 16.7\% of MobSys1-Semantic decisions although it is correct in 39.4\%, yet their probability for it separates these decisions (AUROC 0.61–0.72). A threshold fitted in New York and applied unchanged to Tokyo raises top-1 accuracy by 9.0–24.4 percentage points. Decision models are thus effective rankers, and the open problems are retrieval recall and calibrated abstention. We release the benchmark and the evaluation code.

\end{abstract}

\maketitle

\section{Introduction}
\label{sec:intro}

Next-location prediction consists of predicting the next place an individual will visit \cite{luca2021survey,barbosa2018human}. 
This task significantly impacts problems like location-based recommendation and advertising \cite{ye2011exploiting,zhang2014lore,liu2016predicting,feng2018deepmove}, ride-hailing dispatch and demand prediction \cite{ke2017short,yao2018deep,xu2018large,geng2019spatiotemporal}, disease spreading \cite{balcan2009multiscale,wesolowski2012quantifying,kraemer2020effect,chang2021mobility}, urban planning \cite{yuan2012discovering,batty2013new,zheng2014urban,zhang2016dnn}, and many others \cite{yuan2010tdrive,lu2012predictability,meng2017citywide}.

Over two decades, the field has moved from Markov chains over significant places \cite{ashbrook2003using,gambs2012next,bontorin2025mixing,luca2021survey} to recurrent, attentional and graph neural networks trained end-to-end on check-ins and GPS traces \cite{liu2016predicting,feng2018deepmove,yang2020location,luo2021stan,yang2022getnext,rao2022graph}. While accurate on their training distributions, each model remains bound to a single city and a fixed vocabulary of places. It must be retrained whenever either changes, and it outputs scores over thousands of locations that are difficult to interpret or enrich with external contextual knowledge.

\begin{figure}[t]
\centering
\includegraphics[width=1\linewidth]{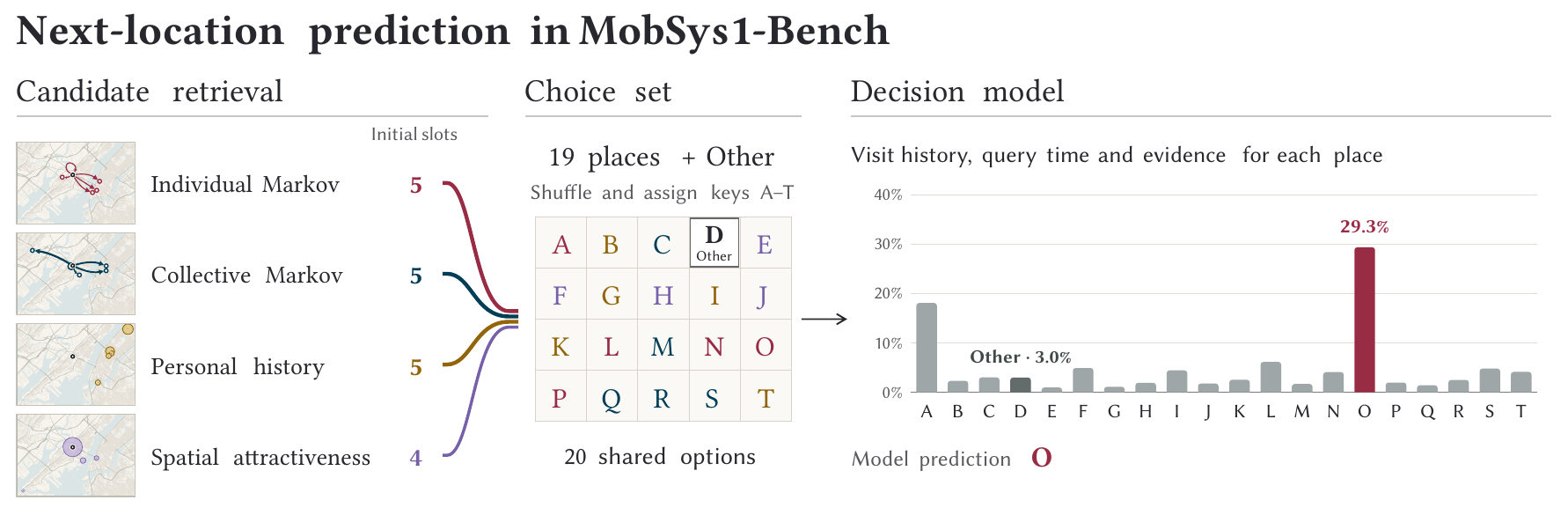}
\caption{\textbf{Overview of the MobSys1-Bench pipeline ($K=20$).} Four leakage-free candidate sources estimated on training data propose 19 unique locations, which are combined with the explicit abstention option (``Other'', $o_\varnothing$), shuffled with an instance-specific seed, and keyed A--T. A decision model receives the user's visit history, the target query time, and per-option past evidence, returning a probability distribution over all 20 keys in a single forward pass.}
\label{fig:pipe}
\end{figure}

More recently, Large Language Models (LLMs) and related techniques such as Retrieval-Augmented Generation (RAG) have shown that serialising trajectories as text enables pretrained models to reason about human movement without training on the target city \cite{xue2022translating,xue2022leveraging,wang2023would,beneduce2025large}, with fine-tuned and agentic variants pushing accuracy further \cite{li2024large,feng2025agentmove,gong2024mobility}.
However, generative LLMs introduce distinct practical limitations: autoregressive token-by-token decoding incurs high latency and output-token costs \cite{beneduce2025large}, predictions are sensitive to how candidate options are ordered \cite{zheng2024large,pezeshkpour2024large}, and model confidence—when accessible at all—is poorly calibrated \cite{kadavath2022language,tian2023just}. 

An emerging class of architectures, the so-called decision models (sometimes referred to as System 1 models) \cite{almeida2026systemone,li2026jeva,rastogi2026small,li2026thinking}, replace text generation with probabilistic scoring over a finite choice set. Given a state and a typed prompt over keyed options, a decision model returns a probability distribution across all candidates in a single forward pass \cite{almeida2026systemone,li2026jeva,rastogi2026small,li2026thinking}. 
In addition, they come with important abilities that solve many of the limitations mentioned for LLMs \cite{almeida2026systemone}. For instance, they provide confidence for their answers, their costs can be significantly smaller than LLMs and, are almost insensitive to the order of options \cite{almeida2026systemone}. 

In this paper we designed a framework to generate a benchmark for decision models and we evaluated 17 decision models on a revised version of the next-location prediction problem that we formalize later.
The input--output structure makes decision models a natural engine for the \emph{choice} step of next-location prediction. Drawing on two-stage recommender systems \cite{covington2016deep,yi2019sampling} and discrete choice theory in travel behavior \cite{mcfadden1974conditional,ben1985discrete,train2009discrete}, we decouple the task into \emph{candidate retrieval} and \emph{contextual choice}: a retrieval stage first proposes a compact set of plausible places from the user's history and collective mobility flows, and a decision model then weighs these alternatives against the user's context to produce a probability distribution over the choice set.
This framing also matches how discrete choice theory has modelled travel behaviour where a person chooses one alternative from a finite choice set, each alternative described by its attributes \cite{mcfadden1974conditional,ben1985discrete,train2009discrete}.

Whether decision models are effective at this spatial choice remains an open question, as no existing benchmark captures the intersection of mobility and choice-based evaluation. Standard mobility benchmarks and libraries evaluate models that score the entire vocabulary of places \cite{wang2021libcity,luca2021survey}; prior LLM studies on next-location prediction rely on small, ad hoc samples with generative prompts \cite{wang2023would,beneduce2025large}; and general-purpose LLM benchmarks omit human mobility altogether \cite{hendrycks2021measuring,liang2023holistic}.

A fair test of decision models must fix the options, so that every model chooses among the same alternatives with the same evidence. Also, it must build the options as a real system would, and keep any information about the answer out of the way they are built. Eventually, it must also allow the true place to be absent, because no retrieval stage has perfect recall.

To this end, this paper introduces MobSys1-Bench, a benchmark for decision models on next-location prediction, and the first large evaluation of these models on the task. The main contributions are the following: 
\begin{itemize}
  \item \textbf{A task definition for choice-based next-location prediction}. The standard definition of next-location prediction is not suitable for decision models. In this paper, we redefine the problem of next-location prediction in such a way that each decision is a frozen text instance with a context, a query time, and $K$ keyed candidate places with per-option evidence. The true next place is among the candidates only if at least one candidate source retrieves it. Otherwise, the correct answer is a dedicated option, ``new or other unseen location''. A model must therefore both rank the candidate places and recognise when none of them is correct, that is, abstain.
  \item \textbf{A leakage-free candidate pooling procedure}. We define a mechanism to identify $K$ next-location candidates from four sources (individual Markov chain, collective Markov chain, historical individual preferences, collective gravity-like attractiveness) estimated on training data only, with a single ``new or other unseen location'' slot in such a way as to have no leakage between training data (used only for training the poolers) and test data. Trajectories are defined using well-established practices \cite{feng2018deepmove}.
  \item \textbf{Two benchmark files and a set of controlled variants}. We provide two benchmark files, one with location semantics and one that contains only geographical information. The semantic benchmark (which we refer to as \textit{MobSys1-Semantic} later in the paper) has 10,684 decisions from Foursquare New York and Tokyo, and trajectories are defined using the well-established pre-processing defined by Feng et al. \cite{feng2018deepmove}. \textit{MobSys1-Geo} has 43,493 decisions and is based on YJMob100K \cite{yabe2024yjmob}. Trajectories are defined as daily movements of an individual.
  
  \item \textbf{An evaluation of 17 decision models} against seven local baselines. We report accuracy, ranking, log-loss and calibration, abstention, cost, analyses of where the correct answers come from, and we study $K$, option order, naming and context length.
\end{itemize}

Empirically, we find that decision models excel at zero-shot spatial ranking. Without any city-specific training, the best model ranks the true destination first (Accuracy@1) in 43\% of Foursquare decisions and 63\% of YJMob100K decisions where the target is among the $K=20$ options, well above the 5\% chance level. Every untrained heuristic performs worse, including personalised Markov chains and time-of-day frequency. Moreover, the true destination appears within the model's top five choices (Accuracy@5) in 84--86\% of all decisions. Conversely, decision models struggle with uncalibrated abstention: they select ``new or other unseen location'' in at most 17\% of Foursquare instances, even though it is the ground truth in 39\% of cases. Crucially, however, their abstention probabilities remain discriminative (AUROC 0.61--0.72), and fitting a single decision threshold in New York and applying it unchanged to Tokyo substantially closes this abstention gap.

Sensitivity analyses further show that these behaviours are robust across experimental settings. Varying the candidate pool size ($K \in \{10, 20, 50\}$) reveals an expected trade-off: as $K$ increases, candidate recall improves while in-option ranking accuracy decreases. Consistent with their set-based scoring architecture, decision models exhibit only marginal sensitivity to candidate ordering, while naming ablations confirm that models actively exploit venue semantics rather than relying solely on numeric statistics. Taken together, our findings indicate that when paired with a well-constructed candidate pool and a calibrated abstention rule, decision models can serve as effective, transferable ranking engines for next-location prediction, leaving candidate recall and calibrated abstention as the primary open challenges.

The test set for the decision models is released at \href{https://huggingface.co/datasets/ssai-trento/mobsys1-bench}{huggingface.co/datasets/ssai-trento/mobsys1-bench} while the code for running the test and the evaluation is released at \href{https://github.com/ssai-trento/mobsys1-bench}{github.com/ssai-trento/mobsys1-bench}

\section{Related Work}
\label{sec:related}
\paragraph{Next-location predictors.} Early predictors of the next place used Markov chains over individual-level significant locations \cite{ashbrook2003using,gambs2012next} and other hand-crafted mobility features \cite{noulas2012mining}. More recently, individual decisions have been mixed with collective decisions using an entropy-based mechanism \cite{bontorin2025mixing}. Deep learning advances turned the next-location prediction task into sequence modelling. ST-RNN added spatial and temporal transition matrices to recurrent networks \cite{liu2016predicting}. DeepMove attended over a user's history of sessions \cite{feng2018deepmove}, and its session preprocessing is still the reference split for Foursquare. Later work addressed sparsity and long-range regularities with gated and long/short-term models \cite{zhao2019go,sun2020go}, flashbacks to similar past states \cite{yang2020location}, and self-attention with geography-aware or spatio-temporal encodings \cite{lian2020geography,luo2021stan,kang2018self,sun2019bert4rec}. Global trajectory graphs and hypergraphs added collaborative structure \cite{yang2022getnext,rao2022graph,yan2023spatio}, and auxiliary tasks improved generalisation \cite{xue2021mobtcast}. Despite their accuracy, these models remain tied to a single city's closed vocabulary of places, must be retrained whenever the venue set changes, and score thousands of locations jointly without isolating candidate choice or handling unseen destinations.

More recently, with the proliferation of LLMs, a parallel line of work expressed mobility data in natural language. \citet{xue2022translating} cast mobility forecasting as language generation, and \citet{xue2022leveraging} and \citet{xue2023promptcast} showed that prompts built from sequences of visits let pretrained language models forecast human mobility and other time series. With instruction-tuned LLMs the approach became zero-shot. LLM-Mob wrote historical and contextual stays into prompts and asked the model for the next place with a rationale \cite{wang2023would}. \citet{beneduce2025large} showed that LLMs are competitive zero-shot next-location predictors across cities, and \citet{feng2024where} and \citet{liang2024exploring} studied next-POI recommendation and prediction under public events. Further work added fine-tuning on trajectory prompts \cite{li2024large}, encoders that inject visiting intentions and travel preferences into an LLM \cite{gong2024mobility}, agentic pipelines with memory and world knowledge \cite{feng2025agentmove}, and LLM agents that generate whole activity trajectories \cite{wang2024large}. Beyond individual trajectories, LLMs have been adapted to spatio-temporal forecasting \cite{li2024urbangpt} and probed for geographic knowledge: they encode coordinates and time in their internal representations \cite{gurnee2024language,manvi2024geollm}. \citet{mai2024opportunities}, \citet{liang2025foundation} and \citet{zhang2025large} discuss the opportunities and open problems of foundation models for geospatial and mobility tasks. Yet formulating mobility prediction as free-form text generation introduces practical bottlenecks: models output place names or identifiers that must be parsed and matched to a catalogue \cite{wang2023would,hou2024large,beneduce2025large}, autoregressive decoding is slow and billed per output token \cite{leviathan2023fast,beneduce2025large}, and option-level confidence is either absent or requires separate elicitation \cite{kadavath2022language,tian2023just}.

Even when LLM-based predictors restrict the prompt to candidate venues drawn from a user's history \cite{wang2023would,beneduce2025large}, existing evaluations leave critical gaps. None isolates the choice step under a controlled, leakage-free candidate generator, nor tests whether the model can abstain when the true destination is not among the proposed options. Furthermore, when generative LLMs answer multiple-choice queries, option ordering and key labels systematically bias their selections \cite{robinson2023leveraging,zheng2024large,pezeshkpour2024large}, and their probability estimates are often poorly calibrated \cite{zhao2021calibrate,jiang2021how,guo2017calibration}, even though models partially encode what they know \cite{kadavath2022language,tian2023just}. Therefore, evaluating architectures designed specifically for closed-set choice requires measuring accuracy alongside strictly proper scoring rules \cite{brier1950verification,gneiting2007strictly}, expected calibration error \cite{naeini2015obtaining,guo2017calibration}, positional-bias and order ablations, and explicit abstention.

\subsection{Decision models}
Decision models, such as those served through OpenRouter's Decisions API \cite{openrouter2026decisions}, represent a distinct paradigm for structured inference. Rather than generating free-form text autoregressively, they accept an application state alongside typed queries (such as a choice among keyed options, a yes/no/unknown judgement, a scalar score and more) and return a typed output accompanied by a probability distribution over all alternatives in a single forward pass. Providers position these architectures as low-latency, deterministic, and calibrated components for operational tasks such as request routing, triage, and policy enforcement. Conceptually, their design mirrors the fast, automatic "System One" mode of dual-process cognition \cite{kahneman2011thinking,evans2013dual}, contrasting with the deliberate, multi-step "System~2" reasoning elicited by chain-of-thought prompting, reasoning models, or agentic loops \cite{wei2022chain,yao2023react}.

In human mobility and transport research, destination and mode choices have long been formalised through discrete choice theory, which models behaviour as selecting one alternative from a finite choice set characterised by observable attributes \cite{mcfadden1974conditional,ben1985discrete,train2009discrete}. Classical models such as the conditional multinomial logit specify parametric utility functions over hand-crafted features and must be estimated separately for each city or population. Decision models adopt the exact same unit of analysis, a contextual state paired with a finite set of attribute-rich alternatives, but replace locally fitted utility parameters with pretrained semantic and numerical representations, enabling zero-shot choice across cities without local parameter estimation.

From a systems perspective, this formulation also aligns with the two-stage retrieval-and-ranking pipeline used in large-scale recommender systems and information retrieval \cite{covington2016deep,yi2019sampling}. 

While generative LLMs have been repurposed as zero-shot listwise or pointwise rankers in search and recommendation \cite{hou2024large,sun2023chatgpt}, they still rely on text generation or token-level probability extraction. Decision models take this architectural separation to its logical conclusion by natively outputting a joint probability distribution over the candidate set. 

Despite this strong structural fit, decision models remain largely unexplored in scientific benchmarks. To our knowledge, they have not yet been systematically evaluated on human mobility prediction.

\subsection{Benchmarks}
In NLP, broad suites such as MMLU, BIG-bench, HELM and AgentBench measure knowledge, reasoning and agentic behaviour \cite{hendrycks2021measuring,srivastava2023beyond,liang2023holistic,liu2024agentbench}. In mobility, public check-in datasets \cite{yang2015modeling}, the DeepMove splits \cite{feng2018deepmove}, open source libraries for reproducibility \cite{wang2021libcity} and, more recently, the city-scale YJMob100K dataset and its open challenge \cite{yabe2024yjmob} serve as common ground. However, benchmarking mobility is partially an open challenge, as data preprocessing and the absence of raw data make proper benchmarking complex \cite{yabe2024enhancing}. MobSys1-Bench sits between the two. It uses the standard mobility datasets and splits, but freezes each decision as a text instance with fixed options, so that any model that can read text and return a distribution over keys can be compared on identical decisions.

\section{Methodology}
\label{sec:method}

\subsection{Task definition}
\label{sec:task}
Let a user's records be a time-ordered sequence $(\ell_1,\tau_1),(\ell_2,\tau_2),\dots$ of locations $\ell_i$ (a venue or a grid cell) and timestamps $\tau_i$, grouped into sessions. A \emph{session} is a maximal block of consecutive records of the same user, so sessions are disjoint, ordered in time and cover all the user's records. A new session starts after a gap of more than 72~h or once the current one holds 10 records for Foursquare, following DeepMove \cite{feng2018deepmove}, and at every new calendar day for YJMob100K. The first 80\% of each user's sessions form the training split used for training the models to pool $K$ candidates and the rest is the test split used for crafting the benchmark and evaluating the decision models. A \emph{decision} is taken at the last record of a test session. With $t$ being the index of the record before it, the earlier records of the same session form the within-session context and $\ell_{t+1}$ is the target, and the decision is the tuple
\begin{equation}
d=\bigl(s_t,\;q_t,\;\mathcal{C}_t),
\end{equation}
with the following components.
\begin{itemize}
  \item The context $s_t$ is a text with three parts. It is formed by a profile of the user built from everything observed before the decision (number of visits and distinct places, the most visited places with their typical hours, and inferred home/work anchors where the data allow it), every earlier record of the current session, and the current place $\ell_t$ with its time.
  \item The query $q_t$ gives the time $\tau_{t+1}$ of the next record and its distance in hours from $\tau_t$.
  
  \item The candidate set $\mathcal{C}_t=\{o_1,\dots,o_K\}$ has $K$ keyed options. $K-1$ of them are places retrieved by the pooling procedure of \S\ref{sec:pooling}. The remaining one is an explicit abstention option $o_\varnothing$, labelled ``New / Other unseen location''. Each place option is shown with its label and with numeric evidence computed from the past only.
\end{itemize}
Concerning the target, it is defined as $y_t=\mathrm{key}(\ell_{t+1})$ if a source retrieved $\ell_{t+1}$, and $y_t=\mathrm{key}(o_\varnothing)$ otherwise. A model receives $(s_t,q_t,\mathcal{C}_t)$ and returns a distribution $\hat p(\cdot\mid s_t,q_t,\mathcal{C}_t)$ over the $K$ keys. Its prediction is the key with the highest probability.

The definition departs from standard next-location prediction in four ways, each chosen to match how a decision model would be deployed. First, the model chooses among $K$ places rather than scoring every place in the city, as the ranking stage of a retrieval--ranking system does \cite{covington2016deep}. The candidate generator is part of the benchmark, so all models face the same options and evidence. Second, the true place is never forced into the set: an always-present target would make the task unrealistically easy, and the inserted option could be recognisable from its features. When the sources miss it, which happens in 39\% of the Foursquare decisions at $K=20$, choosing ``new or other unseen location'' is the only correct answer. The model must therefore detect when none of the options fits, a capability that matters in practice and is rarely tested. Third, following DeepMove's sessions \cite{feng2018deepmove}, only the last record of each test session is a target, and the context shows all earlier records of the same session. Intermediate records do not become decisions. Every decision thus has a different session and the full within-session context, and sessions with many records are not over-weighted. Lastly, the three input fields are exactly the \texttt{context}, \texttt{query} and \texttt{candidates} columns of the released file. Listing~\ref{lst:example} shows an instance.

\begin{lstlisting}[float=false, captionpos=b, label={lst:example}, caption={An abridged \textit{MobSys1-Semantic} instance (New York, row \texttt{l1\_sem:nyc:10:87}). The top block is the \texttt{context} column, the question is the \texttt{query} column and the options are the \texttt{candidates} column. Bracketed codes are stable, anonymised references that tell apart places sharing a category label. For a decision model, the context and query form the \emph{state} and each option becomes one criterion of a single choice question.}]
User profile: 87 past visits across 47 distinct places.
Most visited places:
- Home (private) [c4023a]: 7 visits, typically around 14h, 19h, 23h
- Mexican Restaurant [6b9c21]: 4 visits, typically around 01h, 02h, 03h
  ... (3 more)
Recent visits (oldest first):
- day 137 (Sat) 00:04: Bar [e7f9b1]
- day 137 (Sat) 03:10: Mexican Restaurant [6b9c21]
- day 137 (Sat) 11:34: Salon / Barbershop [1c09f1]
- day 137 (Sat) 14:32: Home (private) [c4023a]
- day 137 (Sat) 15:54: Sporting Goods Shop [d4011d]
- day 138 (Sun) 08:55: Plaza [42b692]
Current: Plaza [42b692] at day 138 (Sun) 08:55.

Question: where will the user be at day 138 (Sun) 17:25 (8.5 h from now)?
Options:
A. Train Station [2819cd] (8.9 km away; visited 0x before; 0x around this hour; 0x right after the
   current place; never visited; area popularity 10.4 per mille at this hour)
D. Sporting Goods Shop [d4011d] (6.2 km away; visited 3x before; 1x around this hour; 0x right after
   the current place; last visit 17 h ago; area popularity 0.0 per mille at this hour)
I. New / Other unseen location
P. Plaza [42b692] (0.0 km away; visited 1x before; 0x around this hour; 0x right after the current
   place; last visit 0 h ago; area popularity 0.0 per mille at this hour; current place)
S. Home (private) [c4023a] (12.6 km away; visited 7x before; ...; last visit 18 h ago; ...)
   ... (15 more options, A-T)                                           
\end{lstlisting}

\subsection{Data, Sessions and Train/Test Splits}
\label{sec:data}

\paragraph{Foursquare.} We use the Foursquare check-in datasets of New York City and Tokyo \cite{yang2015modeling}: 227,428 and 573,703 check-ins by 1,083 and 2,293 users, each with venue, venue category, coordinates, and a local-time offset. Records are ordered by UTC time. Sessions and splits reproduce DeepMove's preprocessing \cite{feng2018deepmove} with its default parameters. We keep users with more than 10 records, and venues with more than 10 check-ins overall or visited more than once by the user. A record within 10 minutes of the previous one is dropped. A new session opens after a gap of more than 72~h or when the session already has more than 10 records. Sessions with at least 5 records and users with at least 5 sessions are kept. The first $\lfloor 0.8\,n\rfloor$ sessions of each user form the training split, and the remaining sessions form the test split. The training set is always used only to train the individual Markov chain, the collective Markov chain, retrieve user historical preferences and train the gravity-like model for spatial attractiveness. These four components are necessary to select the next location candidates to pass to the decision model. The training portion of the data is not used on any other occasion. We use the splits of the geographic track in the same way. 

\paragraph{YJMob100K (geographic track).} YJMob100K \cite{yabe2024yjmob} records, for 100,000 anonymised users of a metropolitan area over 75 days, the 500\,m grid cell occupied in each 30-minute slot. It has no venues or categories. We take a fixed, deterministic sample of 3,000 users and define one session per user-day. Within a day, consecutive records in the same cell are merged into one arrival, so a session is the day's sequence of moves. The first 80\% of the days (days 0--59) form the training split and days 60--74 the test split. Places are labelled by their cell coordinates, and home and work anchors are inferred from night-time and weekday working-hour slots.

Table~\ref{tab:data} summarises the data. \textit{MobSys1-Semantic} contains one decision per test session (10,684), and \textit{MobSys1-Geo} one per test user-day with at least one move (43,493). The true place is a place the user has never visited before in 21.0\% of the \textit{MobSys1-Semantic} decisions and 5.4\% of the \textit{MobSys1-Geo} decisions ($K=20$). Each file is released as Parquet, with six text columns (\texttt{id}, \texttt{dataset}, \texttt{context}, \texttt{query}, \texttt{candidates}, \texttt{target}), and as JSONL with the numeric features and the provenance of every option, which heuristic baselines and the evaluation need.

\begin{table}[t]
\caption{Summary of the two released benchmark suites after preprocessing. Records denote check-ins (Foursquare) or arrivals in a new grid cell (YJMob100K). Decisions correspond to one instance per active test session. $o_\varnothing$ is the share of decisions at $K=20$ whose ground-truth answer is the unseen-location option.}
\label{tab:data}
\resizebox{\linewidth}{!}{%
\begin{tabular}{lrrrrrrrr}
\toprule
 & & & \multicolumn{2}{c}{sessions} & \multicolumn{2}{c}{records} & & \\
\cmidrule(lr){4-5}\cmidrule(lr){6-7}
Benchmark / Subset & users & places & train & test & train & test & decisions & Unseen ($o_\varnothing$) \\
\midrule
\textbf{\textit{MobSys1-Semantic}} & \textbf{3,046} & \textbf{35,406} & \textbf{36,628} & \textbf{10,684} & \textbf{350,331} & \textbf{93,453} & \textbf{10,684} & \textbf{39.4\%} \\
\quad -- Foursquare NYC & 937 & 14,000 & 9,673 & 2,904 & 94,022 & 25,098 & 2,904 & 38.5\% \\
\quad -- Foursquare TKY & 2,109 & 21,406 & 26,955 & 7,780 & 256,309 & 68,355 & 7,780 & 39.8\% \\
\midrule
\textbf{\textit{MobSys1-Geo}} (YJMob100K) & \textbf{3,000} & \textbf{22,604} & \textbf{170,177} & \textbf{43,906} & \textbf{2,114,846} & \textbf{557,396} & \textbf{43,493} & \textbf{21.0\%} \\
\bottomrule
\end{tabular}}
\end{table}

As mentioned, visit counts, typical hours, transitions, recency and the profiles use every record of the user's training split plus earlier records of the current test session. The Markov chains used to retrieve candidates and the area popularity are estimated on the training split only, the latter over all users. No record at or after the decision enters its instance, ensuring a leakage-free test set.

\subsection{Candidate pooling}
\label{sec:pooling}
Figure~\ref{fig:pipe} illustrates the procedure. The $K-1$ place slots are split among four sources by fixed shares. At $K=20$ this gives 5, 5, 5 and 4 slots. The fourth source gives up one slot to ``new or other unseen location''. Sources are filled in a fixed order:
\begin{enumerate}
  \item \textbf{Individual Markov Chain.} The most probable successors of the current place in the user's first-order Markov chain, estimated on the user's training split. When the chain has too few successors, the source backs off to the user's visit frequencies. The model is trained as in \cite{bontorin2025mixing}.
  \item \textbf{Collective Markov Chain.} The same, in the chain of all users, backing off to overall popularity. It brings in places the user has never visited but that others typically reach from the current place. The model is trained as in \cite{bontorin2025mixing}.
  \item \textbf{Historical data.} The user's most frequent and most recent places, interleaved and deduplicated, capturing returns that do not follow from the current place.
  \item \textbf{Spatial Attractiveness.} Locations sampled without replacement from the highest-scoring places under a gravity score $(\mathrm{pop}_h(\ell)+s)/(d(\ell_t,\ell)+\epsilon)^{\beta}$, where $\mathrm{pop}_h$ is the share of all visits to $\ell$ in the query hour and $d$ the distance from the current place ($s=1$, $\epsilon=0.25$\,km, $\beta=1$). These options are nearby and popular at that time, so they look plausible. A conversion of the probability distribution of a gravity-like model into attractiveness scores is justified in \cite{luca2026tsmob}.
\end{enumerate}
Importantly, a place already taken by an earlier source is skipped. A source that runs short passes its unused slots on to the next one, and if every source is exhausted, the set is completed with the most popular places. The ``new or other unseen location'' option is then added. All options, ``new or other unseen location'' included, are shuffled with a seed derived from the instance identifier, and the seed is stored. They are keyed A, B, \dots; when $K$ exceeds the 26 letters, every option receives a number $1,...,K$, so that letters and numbers are never mixed in one instance.

Every place option carries seven numeric features, computed from the past and rendered in a fixed wording (Listing~\ref{lst:example}). They are the distance from the current place, the user's number of visits, visits within $\pm1$~h of the query hour, transitions from the current place, hours since the last visit (or ``never visited''), the area's share of visits at that hour, and flags for the current place and for home/work anchors. 

\paragraph{Design rationale and pooler statistics.} The sources reproduce the main mechanisms of individual mobility: sequential habits (individual Markov), shared flows (collective Markov), returns \cite{pappalardo2015returners} and exploration of nearby, attractive places \cite{zipf1946p1p2,simini2012universal,simini2021deep}. Together they make a candidate set that a deployed retrieval stage could plausibly produce. 

\begin{figure}[t]
\centering
\includegraphics[width=1\linewidth]{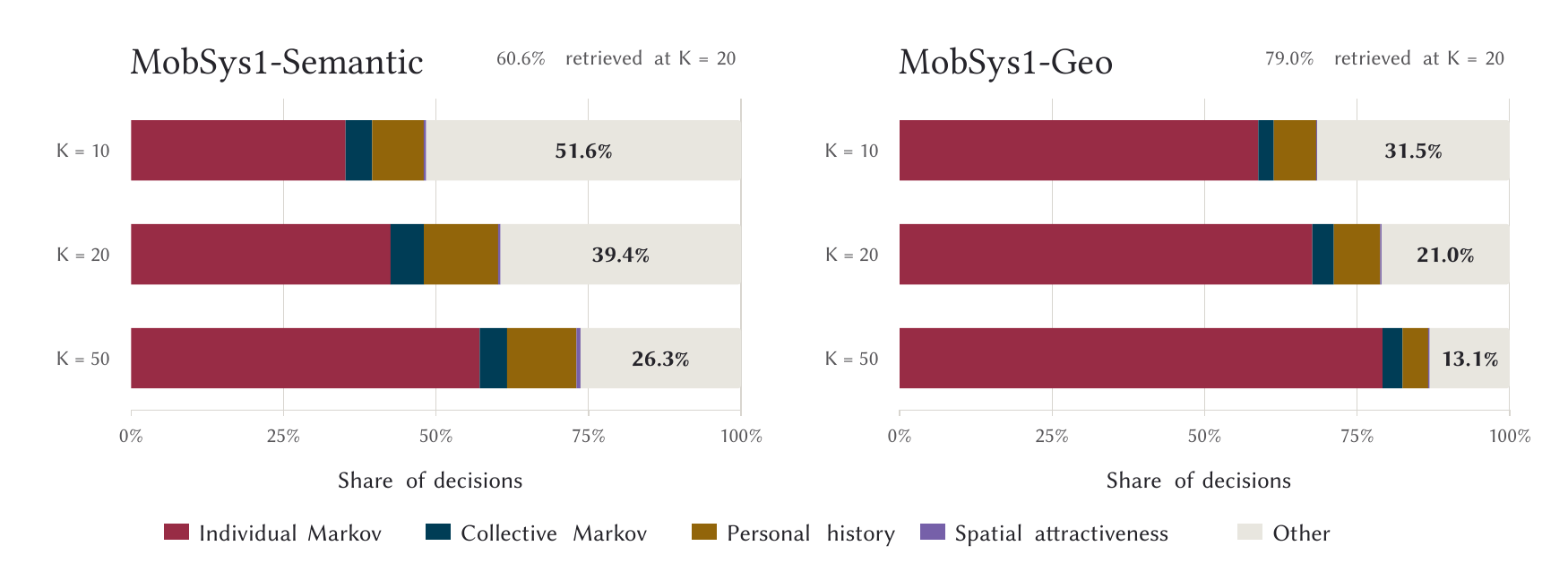}
\caption{\textbf{Candidate pool composition and retrieval coverage across $K \in \{10, 20, 50\}$.} Stacked bars show the share of test decisions whose ground-truth destination is retrieved by each candidate source on \textit{MobSys1-Semantic} (left) and \textit{MobSys1-Geo} (right), versus decisions where no source retrieves the target (``Other'', $o_\varnothing$).}\label{fig:poolcomp}
\end{figure}

 Figure~\ref{fig:poolcomp} shows which source retrieved the true next place. At $K=20$, the user's own Markov chain retrieves it in 42.5\% of the Foursquare decisions and 67.7\% of the YJMob100K decisions. The historical source adds 12.2\% and 7.6\%, and the collective Markov chain 5.5\% and 3.4\%. Spatial negatives almost never contain the target, as intended (0.4\%). Overall, the candidate set contains the true place in 60.6\% (\textit{MobSys1-Semantic}) and 79.0\% (\textit{MobSys1-Geo}) of the decisions. Recall grows with $K$. At $K=50$, ``new or other unseen location'' is the correct answer in only 26.3\% and 13.1\% of the decisions, against 51.6\% and 31.5\% at $K=10$. Choosing $K$ therefore trades the recall of the retrieval stage against the difficulty of the choice, a trade-off we study in \S\ref{sec:kexp}.

\subsection{Querying decision models}
\label{sec:querying}
For a decision model, the instance becomes one request. The \emph{state} is the context followed by the query. A single \emph{choice} question carries a fixed instruction (``Predict individual human mobility: \ldots{} choose where the person will be at the queried time among the candidate next locations'') and one \emph{criterion} per option, keyed by the option key, whose text is the option line of the \texttt{candidates} column. Listing~\ref{lst:example} shows an example of how decision models are queried. The response contains a probability for every key, which is the model's distribution. 
Responses without a probability map fall back to a one-hot distribution on the chosen key and are flagged. 

\subsection{Metrics}
\label{sec:metrics}
Let $\mathcal{D}=\{d_1,\dots,d_N\}$ be the decisions of a file, and for decision $d_n$ let $y_n$ be its target, $\hat p_n(\cdot)$ the distribution returned by a model over its $K$ options, and $\hat y_n=\arg\max_{o\in\mathcal{C}_n}\hat p_n(o)$ the prediction. We write $o_\varnothing$ for the ``new or other unseen location'' option, and $r_n$ for the rank of $y_n$ when the options of $d_n$ are sorted by decreasing $\hat p_n$. The decisions split into $\mathcal{D}_{\mathrm{in}}=\{d_n: y_n\neq o_\varnothing\}$, whose true place is among the options, and $\mathcal{D}_\varnothing=\{d_n: y_n=o_\varnothing\}$, whose correct answer is $o_\varnothing$.

\paragraph{Accuracy and ranking.} Top-$k$ accuracy is the share of decisions whose target is among the $k$ most probable options, $\mathrm{Acc@}k=\frac{1}{N}\sum_{n}\mathbf{1}[r_n\le k]$, which we report for $k\in\{1,5\}$; $\mathrm{Acc@}1$ is the share of correct predictions. The mean reciprocal rank, $\mathrm{MRR}=\frac{1}{N}\sum_{n}1/r_n$, credits a target ranked second or third, which $\mathrm{Acc@}1$ treats as a miss.

\paragraph{Probabilistic quality.} We score the full distribution with a strictly proper scoring rule\cite{gneiting2007strictly}. The negative log-likelihood of the target is $\mathrm{NLL}=-\frac{1}{N}\sum_{n}\log\hat p_n(y_n)$, computed after flooring probabilities at $10^{-6}$ and renormalising (Appendix~\ref{app:repro}). 
Calibration is measured by the expected calibration error of the top-1 confidence $c_n=\hat p_n(\hat y_n)$ \cite{naeini2015obtaining,guo2017calibration}. The interval $[0,1]$ is divided into $M=10$ equal-width bins $B_1,\dots,B_M$, and
\begin{equation}
\mathrm{ECE}=\sum_{m=1}^{M}\frac{|B_m|}{N}\,\Bigl|\,\frac{1}{|B_m|}\sum_{n\in B_m}\mathbf{1}[\hat y_n=y_n]-\frac{1}{|B_m|}\sum_{n\in B_m}c_n\Bigr|,
\end{equation}
the average gap between accuracy and confidence, weighted by the number of decisions in each bin.

\paragraph{Ranking versus abstention.} Because a single accuracy mixes the ability to rank the options with the ability to recognise that none of them fits, we also report the two separately. \emph{In-option accuracy} is $\mathrm{Acc@}1$ on $\mathcal{D}_{\mathrm{in}}$, $\frac{1}{|\mathcal{D}_{\mathrm{in}}|}\sum_{n\in\mathcal{D}_{\mathrm{in}}}\mathbf{1}[\hat y_n=y_n]$, and \emph{abstention accuracy} is the same quantity on $\mathcal{D}_\varnothing$, i.e.\ the share of those decisions in which $o_\varnothing$ is predicted. The \emph{abstention rate} $\frac{1}{N}\sum_{n}\mathbf{1}[\hat y_n=o_\varnothing]$ is the share of all decisions in which $o_\varnothing$ is predicted, to be compared with its base rate $|\mathcal{D}_\varnothing|/N$. Finally, we measure whether $\hat p_n(o_\varnothing)$ separates the two cases, independently of any threshold, with the area under the ROC curve,
\begin{equation}
\mathrm{AUROC}=\Pr\bigl(\hat p_i(o_\varnothing)>\hat p_j(o_\varnothing)\bigr),\qquad i\in\mathcal{D}_\varnothing,\; j\in\mathcal{D}_{\mathrm{in}},
\end{equation}
with ties counted as one half; $0.5$ corresponds to no separation.

\paragraph{Calibrated abstention.} A model that ranks well but abstains too rarely can be corrected by a threshold on its own probability for $o_\varnothing$. For $\theta\in[0,1]$, the thresholded prediction is
\begin{equation}
\hat y_n^{\theta}=\begin{cases} o_\varnothing & \text{if } \hat p_n(o_\varnothing)\ge\theta,\\ \arg\max_{o\in\mathcal{C}_n\setminus\{o_\varnothing\}}\hat p_n(o) & \text{otherwise.}\end{cases}
\end{equation}
The threshold $\theta^\ast$ is chosen to maximise the $\mathrm{Acc@}1$ of $\hat y^{\theta}$ on a fitting set $\mathcal{F}$, and $\mathrm{Acc@}1$ is then reported on a disjoint evaluation set $\mathcal{E}$. On \textit{MobSys1-Semantic}, $\mathcal{F}$ is New York and $\mathcal{E}$ is Tokyo, a zero-shot transfer across cities; on \textit{MobSys1-Geo}, the decisions are split into two halves by a hash of their identifier. As a ceiling, the \emph{oracle} predicts $o_\varnothing$ exactly when $y_n=o_\varnothing$ and the model's most probable place otherwise. Its accuracy, $\frac{1}{|\mathcal{E}|}\bigl(|\mathcal{E}\cap\mathcal{D}_\varnothing|+\sum_{n\in\mathcal{E}\cap\mathcal{D}_{\mathrm{in}}}\mathbf{1}[\arg\max_{o\neq o_\varnothing}\hat p_n(o)=y_n]\bigr)$, is the accuracy the model's ranking would reach with perfect abstention.

\subsection{Baselines}
\label{sec:baselines}
All baselines read the same frozen options and features. Every heuristic gives ``new or other unseen location'' a constant pseudo-score and normalises the scores over the options.
\begin{itemize}
  \item \textbf{uniform}: equal probability for every option.
  \item \textbf{frequency}: the user's visit count \cite{luca2021survey}.
  \item \textbf{frequency\_at\_hour}: visits around the query hour, plus a small multiple of total visits \cite{luca2021survey, barbosa2018human}.
  \item \textbf{recency}: exponential decay in the hours since the last visit ($\tau=24$\,h) \cite{barbosa2018human, luca2021survey}.
  \item \textbf{markov}: the user's transitions from the current place, backed off to visit counts \cite{ashbrook2003using,gambs2012next,bontorin2025mixing}.
  \item \textbf{nearest}: inverse distance from the current place \cite{luca2021survey, barbosa2018human}.
  \item \textbf{gravity}: popularity at the query hour over distance \cite{zipf1946p1p2, simini2021deep, barbosa2018human}.
\end{itemize}

Exact hyperparameters for each baseline are reported in Appendix~\ref{app:repro}. 

\subsection{Decision Models}
In this paper, we tested the following decision models: Groundhog-1 \cite{baseten2026bison}, Bison-1 \cite{baseten2026bison}, Elephant-1 \cite{baseten2026elephant}, Microsoft Decision-1.1 \cite{microsoft2026decision}, Liquid D1.1 \cite{liquid2026d11}, Liquid D1.2 and Liquid D1.2 Ultra \cite{liquid2026d12}, HeyGen Decision-1 \cite{heygen2026decision}, Perplexity Decider v1.3 and Perplexity Decider Flash v1.3 \cite{perplexity2026decider}, Gemini Decision-1 \cite{google2026gemini}, Drex Max Finance \cite{nace2026drex}, Morph Reflex \cite{morph2026reflex}, Span-02 \cite{respan2026span02}, Jev-1.14 \cite{almeida2026systemone}, GPT-6 Luna Decisions \cite{openai2026decisions}, and Cloudflare Clef \cite{cloudflare2026clef}. All the models are tested using OpenRouter APIs. Additional details can be found in Appendix \ref{app:repro}.

\subsection{Sensitivity analyses and ablations}
\label{sec:ablations}
Beyond the main evaluation, we run one experiment and a set of ablations to test what drives the choices of the decision models and how robust they are to the way a decision is presented. Their goal is to explain the main results rather than to rank the models again, so some of them use a fixed subset of the benchmark. The order and naming ablations use a slice of 2,000 decisions per file, whereas the positional-bias, context-length and provenance analyses use the full main files.

\paragraph{Number of options.} The same decisions are rebuilt with $K=10$ and $K=50$ options. This varies the recall of the candidate stage and the difficulty of the choice together.
\paragraph{Option order.} A fixed slice of 2,000 decisions per file is presented with its options in three seeded orders. We measure whether the predicted place stays the same across orders and how much accuracy varies. Because keys are assigned after a random shuffle in every file, we can also measure \emph{positional bias} on the full main files. If a model ignored the keys, the distribution of its predictions over key positions would follow that of the targets. We report the ratio between the two and a $\chi^2$ test.
\paragraph{Place names.} The 2,000 Foursquare decisions of the slice are also presented with anonymous names (\texttt{POI\_1}, \texttt{POI\_2}, \dots, consistent within an instance), keeping only distance and visit counts as evidence. The paired difference measures how much the models rely on semantic labels, with a bootstrap interval.
\paragraph{Context length and provenance.} We break accuracy down by the number of records in the session context and by the source that retrieved the target.

\section{Results}
\label{sec:results}

We evaluate 17 decision models (Table~\ref{tab:main}). Models are identified by their API identifiers. Multiple providers disclose little about their architecture or training, so we treat them as black boxes and do not report parameter counts. Each tested model received every decision of \textit{MobSys1-Semantic} and \textit{MobSys1-Geo}.

\begin{table}[t]
\caption{Main results at $K=20$ on \textit{MobSys1-Semantic} ($n=10,684$) and \textit{MobSys1-Geo} ($n=43,493$). $\uparrow$: higher is better; $\downarrow$: lower is better. Bold: best decision model per column.}
\label{tab:main}
\scriptsize \setlength{\tabcolsep}{3.2pt}
\resizebox{\linewidth}{!}{%
\begin{tabular}{ll|rrrrr|rrrrr}
\toprule
 & & \multicolumn{5}{c|}{\textit{MobSys1-Semantic}} & \multicolumn{5}{c}{\textit{MobSys1-Geo}} \\
 & Model & Acc@1$\uparrow$ & Acc@5$\uparrow$ & MRR$\uparrow$ & NLL$\downarrow$ & ECE$\downarrow$ & Acc@1$\uparrow$ & Acc@5$\uparrow$ & MRR$\uparrow$ & NLL$\downarrow$ & ECE$\downarrow$ \\
\midrule
\multirow{17}{*}{\rotatebox[origin=c]{90}{Decision models (zero-shot)}}
 & Bison-1 & \textbf{0.301} & \textbf{0.842} & \textbf{0.523} & 2.37 & 0.273 & 0.312 & 0.848 & 0.540 & 2.05 & 0.220 \\
 & Gemini Decision-1 & 0.297 & 0.821 & 0.503 & \textbf{2.09} & 0.132 & \textbf{0.503} & \textbf{0.864} & \textbf{0.649} & \textbf{1.71} & \textbf{0.025} \\
 & HeyGen Decision-1 & 0.296 & 0.832 & 0.519 & 2.84 & 0.442 & 0.269 & 0.852 & 0.515 & 2.67 & 0.436 \\
 & Elephant-1 & 0.277 & 0.836 & 0.500 & 2.21 & 0.187 & 0.415 & 0.860 & 0.596 & 1.87 & 0.070 \\
 & PPLX Decider v1.3 & 0.262 & 0.686 & 0.447 & 2.63 & 0.301 & 0.436 & 0.729 & 0.580 & 2.13 & 0.134 \\
 & Morph Reflex & 0.259 & 0.780 & 0.471 & 2.62 & 0.352 & 0.336 & 0.817 & 0.543 & 2.30 & 0.307 \\
 & Liquid D1.2 Ultra & 0.258 & 0.802 & 0.471 & 2.16 & \textbf{0.092} & 0.359 & 0.817 & 0.549 & 1.95 & 0.081 \\
 & Microsoft Decision-1.1 & 0.247 & 0.765 & 0.451 & 2.63 & 0.308 & 0.477 & 0.830 & 0.623 & 2.05 & 0.147 \\
 & Drex Max Finance & 0.245 & 0.649 & 0.427 & 2.53 & 0.221 & 0.397 & 0.772 & 0.568 & 1.99 & 0.060 \\
 & GPT-6 Luna Decisions & 0.241 & 0.681 & 0.432 & 3.59 & 0.327 & 0.349 & 0.718 & 0.517 & 3.98 & 0.342 \\
 & Liquid D1.1 & 0.233 & 0.625 & 0.412 & 2.49 & 0.182 & 0.393 & 0.759 & 0.555 & 1.99 & 0.066 \\
 & Groundhog-1 & 0.229 & 0.786 & 0.448 & 2.85 & 0.378 & 0.280 & 0.833 & 0.517 & 2.21 & 0.258 \\
 & Liquid D1.2 & 0.229 & 0.610 & 0.407 & 2.58 & 0.213 & 0.422 & 0.756 & 0.576 & 1.97 & 0.063 \\
 & Cloudflare Clef & 0.227 & 0.561 & 0.395 & 2.62 & 0.151 & 0.416 & 0.752 & 0.572 & 2.05 & 0.049 \\
 & PPLX Decider Flash v1.3 & 0.222 & 0.772 & 0.428 & 2.90 & 0.415 & 0.371 & 0.730 & 0.534 & 2.33 & 0.230 \\
 & Span-02 & 0.220 & 0.746 & 0.434 & 4.20 & 0.582 & 0.313 & 0.820 & 0.528 & 2.96 & 0.445 \\
 & Jev-1.14 & 0.203 & 0.625 & 0.387 & 4.74 & 0.458 & 0.253 & 0.723 & 0.473 & 3.98 & 0.392 \\
\midrule
\multirow{7}{*}{\rotatebox[origin=c]{90}{Baselines}}
 & Markov & 0.255 & 0.634 & 0.433 & 2.38 & 0.039 & 0.443 & 0.722 & 0.581 & 2.02 & 0.092 \\
 & Frequency at hour & 0.239 & 0.576 & 0.405 & 2.48 & 0.095 & 0.470 & 0.725 & 0.598 & 2.11 & 0.102 \\
 & Frequency & 0.199 & 0.451 & 0.342 & 3.05 & 0.107 & 0.360 & 0.706 & 0.518 & 2.56 & 0.031 \\
 & Gravity & 0.101 & 0.388 & 0.257 & 3.67 & 0.333 & 0.043 & 0.524 & 0.265 & 2.95 & 0.226 \\
 & Nearest & 0.098 & 0.335 & 0.237 & 3.39 & 0.184 & 0.000 & 0.359 & 0.188 & 3.19 & 0.307 \\
 & Recency & 0.098 & 0.573 & 0.297 & 3.89 & 0.369 & 0.000 & 0.431 & 0.230 & 3.13 & 0.200 \\
 & Uniform & 0.045 & 0.245 & 0.176 & 3.00 & 0.005 & 0.050 & 0.250 & 0.180 & 3.00 & 0.000 \\
\bottomrule
\end{tabular}}
\end{table}

\subsection{Main results}
Table~\ref{tab:main} reports the main metrics and Appendix Figure~\ref{fig:cost} relates accuracy to cost. 95\% confidence intervals for the metrics are reported in square brackets. As a reminder, all decision models are evaluated in a zero-shot fashion, meaning that they are neither trained nor fine-tuned. 

 On \textit{MobSys1-Semantic}, Bison-1 (0.301 [0.293, 0.310]), Gemini Decision-1 (0.297 [0.289, 0.306]) and HeyGen Decision-1 (0.296 [0.287, 0.304]) reach Acc@1 values that are close to 30\%. The best heuristic, the individual Markov chain, reaches 0.255 [0.247, 0.263]. The gap is wider on Acc@5, where the same three models score 0.842 [0.835, 0.849], 0.821 [0.814, 0.828] and 0.832 [0.825, 0.839], and the Markov chain scores 0.634 [0.625, 0.644]. On \textit{MobSys1-Geo}, Gemini Decision-1 reaches 0.503 [0.499, 0.508] and Microsoft Decision-1.1 0.477 [0.473, 0.482], ahead of frequency by hour (0.470 [0.466, 0.475]) and the Markov chain (0.443 [0.439, 0.448]).

\begin{figure}[t]
\centering
\includegraphics[width=.9\linewidth]{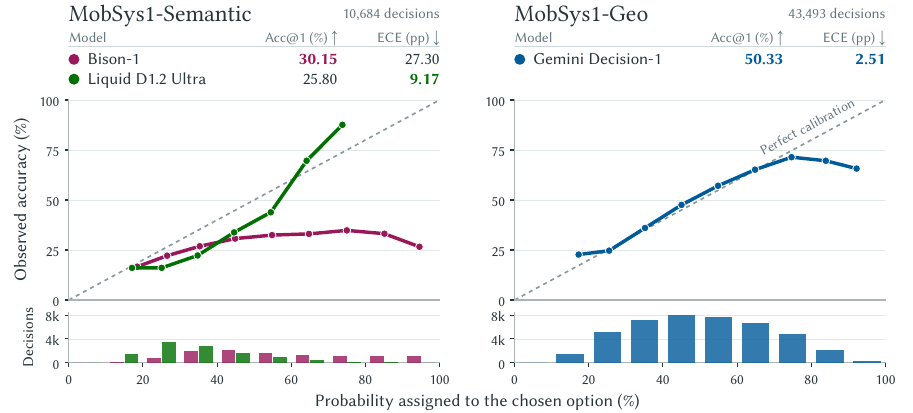}
\caption{\textbf{Accuracy and calibration of next-location predictions ($K=20$).}
Each panel shows the models with the highest top-1 accuracy (Acc@1) or lowest expected calibration error (ECE) on that dataset (best values in bold). Points compare mean confidence with observed accuracy in 10-percentage-point bins with at least 30 decisions. Points below the diagonal indicate overconfidence. Bars count all decisions by bin. Appendix Figure~\ref{fig:reliability_all_curves} shows the curves for all 17 models on both datasets.}
\label{fig:reliability}
\end{figure}

Interestingly, the best decision models reach a lower NLL than every heuristic. Gemini Decision-1 scores 2.09 [2.06, 2.11] on \textit{MobSys1-Semantic} and 1.71 [1.69, 1.72] on \textit{MobSys1-Geo}, against 2.38 [2.36, 2.40] and 2.02 [2.01, 2.03] for the Markov chain and 3.00 for the uniform distribution, whose NLL is constant. Several models, however, put the highest probabilities on one option and are often wrong. On \textit{MobSys1-Semantic}, the NLL of TypeSafe Jev-1.14 (4.74 [4.65, 4.83]), Respan Span-02 (4.20 [4.14, 4.25]) and GPT-6 Luna Decisions (3.59 [3.52, 3.66]) is worse than that of the uniform distribution, and the ECE reaches 0.582 [0.573, 0.590] (Span-02). Figure~\ref{fig:reliability} shows both behaviours. Gemini Decision-1 is close to the diagonal on \textit{MobSys1-Geo} (ECE 0.025 [0.021, 0.030]), whereas Bison-1 and HeyGen Decision-1 are over-confident: their accuracy does not exceed 0.41 in any confidence bin on either file.

All evaluated models cost under \$0.46 per 1,000 decisions, and higher API cost does not guarantee higher accuracy; the empirical Pareto frontier is spanned by Perplexity Decider v1.3 (free), Elephant-1 and Microsoft Decision-1.1 (\$0.07--0.08/1k), and Gemini Decision-1 and Bison-1 ($\approx$\$0.18/1k; Appendix Figure~\ref{fig:cost}).

\subsection{Ranking versus abstention}
\label{sec:nullres}
\begin{figure}[t]
\centering
\includegraphics[width=0.95\linewidth]{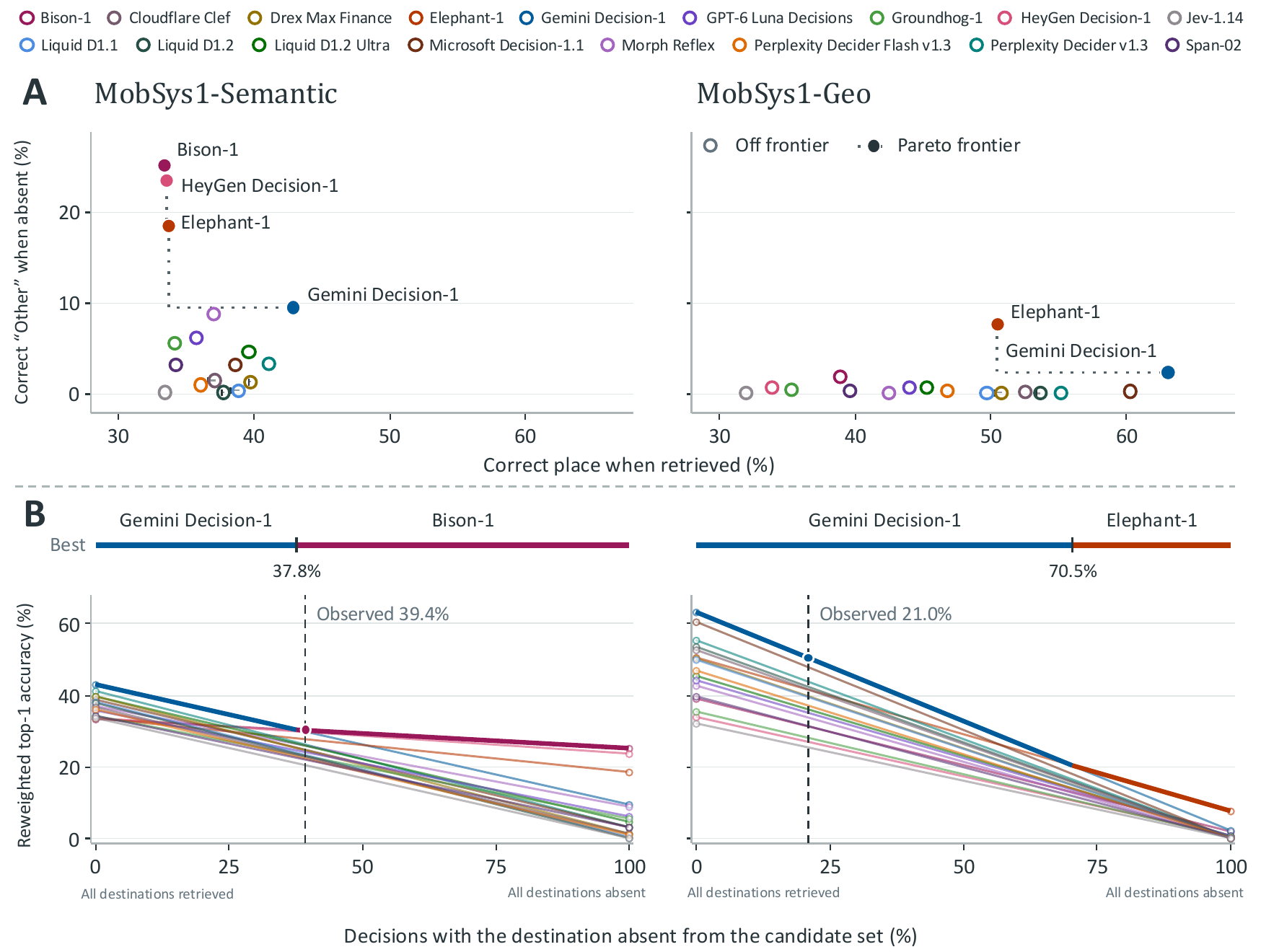}
\caption{\textbf{Conditional accuracy and sensitivity to destination absence at $K=20$.}
Both panels show all 17 decision models on MobSys1-Semantic and MobSys1-Geo.
\textbf{(A)} Top-1 accuracy when the true destination is retrieved ($A_{\mathrm{place}}$) and the rate of correct \emph{Other} responses when it is absent ($A_{\mathrm{Other}}$). Filled circles and the dotted staircase mark the Pareto frontier. Short horizontal lines connect displaced markers to ticks at their measured positions.
\textbf{(B)} Reweighted top-1 accuracy, $(1-p)A_{\mathrm{place}}+pA_{\mathrm{Other}}$, as the share $p$ of decisions with absent destinations varies. The conditional accuracies are held fixed, so the endpoints at $p=0$ and $p=1$ recover the two values in~(A). The coloured strip and thick line segments identify the model with the highest reweighted accuracy. Ticks on the strip mark ties for first place at 37.8\% on MobSys1-Semantic and 70.5\% on MobSys1-Geo. Vertical dashed lines mark the observed absence rates of 39.4\% and 21.0\%, respectively.}
\label{fig:nullsplit}
\end{figure}

Figure~\ref{fig:nullsplit} and Appendix Table~\ref{tab:null}  separate the two halves of the task.

\paragraph{Ranking.} On decisions where the true place is among the options, decision models rank it first in 33--43\% of the \textit{MobSys1-Semantic} decisions and 32--63\% of the \textit{MobSys1-Geo} decisions as reported in Appendix Table~\ref{tab:null}. The best, Gemini Decision-1 (0.429 and 0.631), is ahead of every untrained heuristic (frequency by hour: 0.390 and 0.595; Markov: 0.355 and 0.561). Ranking quality also depends on where the true place came from (Appendix Table~\ref{tab:pool}). When the user's own Markov chain retrieved it (70\% of the \textit{MobSys1-Semantic} in-option decisions and 86\% of the \textit{MobSys1-Geo} ones), the best models are right in 50--54\% and 60--69\% of the cases. When it is a place others go to from the current place (collective Markov chain), or a frequent place that does not follow from the current one (historical), accuracy drops to 9--23\% and 6--36\%. Decision models are notably better than the heuristics on these harder cases on \textit{MobSys1-Semantic} (0.09--0.23 against 0.02--0.13 for the Markov chain and frequency by hour). They appear to use the semantic labels and the time of day to recognise plausible non-sequential moves.

\paragraph{Abstention.} ``New or other unseen location'' is the correct answer in 39.4\% (\textit{MobSys1-Semantic}) and 21.0\% (\textit{MobSys1-Geo}) of the decisions, yet decision models choose it in at most 16.7\% and 3.4\% of them. Most choose it almost never. In particular, twelve models choose it in less than 4\% of the \textit{MobSys1-Semantic} decisions. Their accuracy on ``new or other unseen location'' decisions is correspondingly low (0.001--0.25 on \textit{MobSys1-Semantic}). However, this is not due to a lack of information. Indeed, the AUROC of $\hat p(o_\varnothing)$ for separating ``new or other unseen location'' decisions from the others is 0.62--0.69 on \textit{MobSys1-Semantic} and 0.61--0.72 on \textit{MobSys1-Geo} (Appendix Table~\ref{tab:null}). 
Figure~\ref{fig:nullsplit}B shows how this ranking--abstention trade-off determines the best model as retrieval coverage varies: Gemini Decision-1 leads whenever fewer than 37.8\% of destinations are absent on \textit{MobSys1-Semantic} and fewer than 70.5\% on \textit{MobSys1-Geo}, beyond which models that abstain more frequently (Bison-1 and Elephant-1) overtake it.

\subsection{Recovering abstention with one threshold}
\label{sec:gate}
Because $\hat p(o_\varnothing)$ is informative, a single threshold may be enough to fix abstention. For instance, this can happen by forcing models to predict ``new or other unseen location'' when $\hat p(o_\varnothing)\ge\theta$, and otherwise the most probable place. Table~\ref{tab:gate} fits $\theta$ on New York and applies it unchanged to Tokyo, a different city on a different continent. On \textit{MobSys1-Geo}, $\theta$ is fitted on half of the decisions and applied to the other half.

\begin{table}[t]
\caption{Calibrated abstention. Argmax is the Acc@1 of the model's top choice. Threshold is the Acc@1 obtained by predicting ``new or other unseen location'' ($o_\varnothing$) whenever $\hat p(o_\varnothing)\ge\theta$, with $\theta$ fitted on New York and applied to Tokyo for \textit{MobSys1-Semantic}, and fitted on a hashed half of the decisions and applied to the other half for \textit{MobSys1-Geo}. $\Delta$ is the gain of the threshold over the argmax. Oracle is the accuracy of perfect abstention combined with the model's own ranking. All values are computed on the decisions to which $\theta$ is applied. The last row gives the accuracy of always predicting $o_\varnothing$ on the same decisions. Bold marks the best value in each column.}
\label{tab:gate}
\scriptsize \setlength{\tabcolsep}{4pt}
\resizebox{\linewidth}{!}{%
\begin{tabular}{l|cccc|cccc}
\toprule
 & \multicolumn{4}{c|}{\textit{MobSys1-Semantic} (fit on New York, applied to Tokyo)} & \multicolumn{4}{c}{\textit{MobSys1-Geo} (fit on one half, applied to the other)} \\
Model & Argmax$\uparrow$ & Threshold$\uparrow$ & $\Delta\uparrow$ & Oracle$\uparrow$ & Argmax$\uparrow$ & Threshold$\uparrow$ & $\Delta\uparrow$ & Oracle$\uparrow$ \\
\midrule
Bison-1 & 0.276 & 0.365 & +0.090 & 0.589 & 0.314 & 0.354 & +0.041 & 0.519 \\
Gemini Decision-1 & 0.276 & 0.450 & +0.175 & \textbf{0.642} & \textbf{0.503} & \textbf{0.518} & +0.015 & \textbf{0.708} \\
HeyGen Decision-1 & \textbf{0.277} & 0.430 & +0.153 & 0.589 & 0.272 & 0.348 & \textbf{+0.076} & 0.479 \\
Elephant-1 & 0.255 & 0.399 & +0.143 & 0.591 & 0.416 & 0.442 & +0.026 & 0.613 \\
PPLX Decider v1.3 & 0.243 & \textbf{0.466} & +0.223 & 0.629 & 0.437 & 0.474 & +0.037 & 0.645 \\
Morph Reflex & 0.233 & 0.420 & +0.187 & 0.603 & 0.336 & 0.407 & +0.071 & 0.545 \\
Liquid D1.2 Ultra & 0.235 & 0.434 & +0.199 & 0.618 & 0.359 & 0.416 & +0.057 & 0.566 \\
Microsoft Decision-1.1 & 0.224 & 0.448 & +0.224 & 0.612 & 0.478 & 0.490 & +0.011 & 0.687 \\
Drex Max Finance & 0.225 & 0.422 & +0.197 & 0.618 & 0.399 & 0.437 & +0.038 & 0.607 \\
GPT-6 Luna Decisions & 0.219 & 0.389 & +0.170 & 0.597 & 0.349 & 0.381 & +0.033 & 0.556 \\
Liquid D1.1 & 0.211 & 0.455 & \textbf{+0.244} & 0.608 & 0.393 & 0.452 & +0.058 & 0.602 \\
Groundhog-1 & 0.203 & 0.399 & +0.196 & 0.583 & 0.281 & 0.332 & +0.051 & 0.489 \\
Liquid D1.2 & 0.206 & 0.440 & +0.235 & 0.603 & 0.424 & 0.475 & +0.051 & 0.632 \\
Cloudflare Clef & 0.204 & 0.427 & +0.223 & 0.597 & 0.415 & 0.445 & +0.030 & 0.624 \\
PPLX Decider Flash v1.3 & 0.201 & 0.439 & +0.238 & 0.595 & 0.372 & 0.425 & +0.053 & 0.580 \\
Span-02 & 0.195 & 0.409 & +0.215 & 0.582 & 0.315 & 0.369 & +0.053 & 0.524 \\
Jev-1.14 & 0.181 & 0.383 & +0.202 & 0.578 & 0.252 & 0.310 & +0.057 & 0.461 \\
\midrule
Always $o_\varnothing$ & \multicolumn{4}{c|}{0.398} & \multicolumn{4}{c}{0.209} \\
\bottomrule
\end{tabular}}
\end{table}

We fit $\theta$ by exhaustive search, i.e.\ by empirical risk minimisation of the 0--1 loss over a one-dimensional family of rules. The Acc@1 of the rule changes only when $\theta$ crosses an observed value of $\hat p(o_\varnothing)$, so we evaluate it at 0, at 1 and at the quantiles of the model's $\hat p(o_\varnothing)$ on the fitting set at every 0.25 percentile. We keep the value with the highest accuracy and take the median in case of ties.

On Foursquare Tokyo, the threshold lifts every decision model, by 9--24 percentage points. Four models reach Acc@1 between 0.448 and 0.466 (Perplexity Decider v1.3: from 0.243 to 0.466; Liquid D1.1: 0.211 to 0.455; Gemini Decision-1: 0.276 to 0.450; Microsoft Decision-1.1: 0.224 to 0.448).  The ceiling of perfect abstention, where the model's ranking is kept and ``new or other unseen location'' is answered exactly when it is right, is 0.58--0.64. On \textit{MobSys1-Geo} the gains are smaller (1--8 points), because ``new or other unseen location'' is rarer and the models' $\hat p(o_\varnothing)$ is very small. The 0.708 obtained by Gemini Decision-1 shows how much accuracy a better abstention mechanism could recover. The threshold uses only labels from a \emph{different city}, which is the situation of a practitioner deploying a decision model in a new place.

\subsection{Spatial and temporal heterogeneity}
\label{sec:spatiotemporal}

The aggregate metrics reported in the previous sections average over diverse urban environments and times of the week. In human mobility, however, predictability is neither spatially uniform nor temporally stationary: residential routines, dense commercial districts, weekday commuting, and weekend exploration impose markedly different demands on both candidate retrieval and choice models. To examine where and when zero-shot decision models succeed or fail, we disaggregate top-1 accuracy at $K=20$ first across geographic space (New York, Tokyo, and YJMob100K) and then across the weekly cycle (weekdays versus weekends).

\begin{figure}[!htbp]
\centering
\includegraphics[width=1\linewidth]{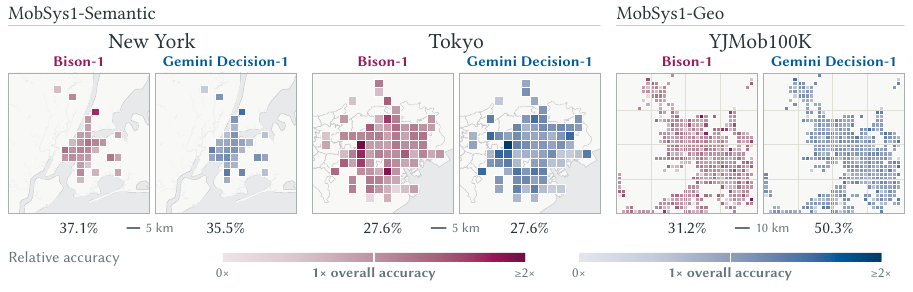}
\caption{\textbf{Spatial accuracy of the two benchmark track leaders at $K=20$.}
Bison-1 and Gemini Decision-1 have the highest overall Acc@1 on MobSys1-Semantic and MobSys1-Geo, respectively. Both models are shown on the same three cohorts: New York, Tokyo, and YJMob100K.
Each 3~km square groups decisions by their observed destination. Cell colour shows local Acc@1 relative to the same model's overall Acc@1 in that cohort, including decisions outside the displayed cells. At $1\times$, local and overall accuracy coincide. The model-specific colour scales have matched luminance and saturate at $2\times$.
Displayed cells contain at least 20 decisions from at least five distinct users. Percentages below the maps show overall cohort Acc@1. YJMob100K is shown in its anonymised grid. Appendix Figure ~\ref{fig:spatial-atlas} shows all 17 decision models.}
\label{fig:spatial}
\end{figure}

\paragraph{Spatial heterogeneity.}
Aggregate scores conceal pronounced geographic variation across neighbourhoods. Figure~\ref{fig:spatial} maps local Acc@1 relative to each model's cohort-wide average for the two track leaders (Bison-1 and Gemini Decision-1) across New York, Tokyo, and YJMob100K, while Appendix Figure~\ref{fig:spatial-atlas} shows all 17 models. Across all three study areas, predictability is spatially uneven: in Tokyo, both models exceed their city-wide average (27.6\%) in western and inner-suburban wards (e.g., around Ch\=ofu and Nerima) while dropping below average along the denser commercial core and eastern waterfront (Tokyo Bay), whereas New York exhibits higher overall accuracy (37.1\% and 35.5\%) and a more uniform profile across Manhattan. On YJMob100K, Gemini Decision-1 not only achieves a markedly higher cohort Acc@1 than Bison-1 (50.3\% vs.\ 31.2\%), but also maintains a more consistent spatial distribution across the metropolitan grid.

\begin{figure}[!htbp]
\centering
\includegraphics[width=0.95\linewidth]{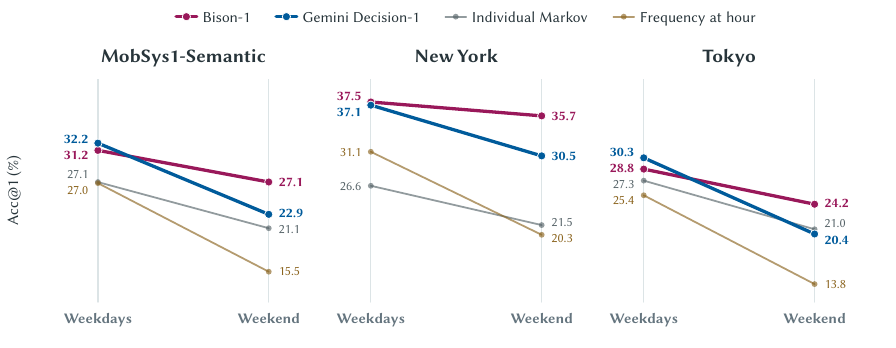}
\caption{\textbf{Weekday versus weekend Acc@1 on \textit{MobSys1-Semantic} at $K=20$.}
Slopegraphs compare top-1 accuracy on weekdays ($n=7,856$) and weekends ($n=2,828$) overall and separately for New York and Tokyo, contrasting the two track leaders (Bison-1, Gemini Decision-1) with the strongest heuristics (Individual Markov, Frequency at hour). Appendix Table~\ref{tab:mobsys-weekend-full} reports all 17 decision models and 7 baselines.}
\label{fig:weekend}
\end{figure}

\paragraph{Temporal heterogeneity (weekdays vs.\ weekends).}
Predictability also varies sharply across the weekly cycle. Figure~\ref{fig:weekend} compares weekday and weekend Acc@1 on \textit{MobSys1-Semantic} for the two track leaders and the strongest heuristics (full results for all 17 models and 7 baselines appear in Appendix Table~\ref{tab:mobsys-weekend-full}). Every method loses accuracy on weekends, when commuting routines weaken and non-routine or unseen destinations become more frequent. However, models degrade at very different rates: \texttt{Frequency at hour} drops by 11.5 percentage points overall (down to 13.8\% in Tokyo), and Gemini Decision-1—which leads on weekdays (32.2\% overall; 30.3\% in Tokyo)—loses 9.3 points overall (falling slightly below Individual Markov on Tokyo weekends, 20.4\% vs.\ 21.0\%). By contrast, Bison-1 is markedly more resilient ($-$4.1 points overall; only $-$1.8 points in New York), consistent with its higher abstention rate when routine candidates fail to cover weekend exploration.

\subsection{Ablations}
\label{sec:ablres}

\paragraph{Number of options}
\label{sec:kexp}
As the performance of decision models may depend on the number of options, we also tested their ability to predict the next location with 10 and 50 options extracted from the poolers. Results in terms of Acc@1 are summarized in Appendix Table~\ref{app:kexp}. Each model is evaluated on the decisions it answered at $K=10,20,50$. Going from 10 to 50 options lowers the share of ``new or other unseen location'' answers from 50\% to 26\%, but makes the choice among places harder. In-option Acc@1 falls for every model, e.g.\ from 0.51 to 0.43 and 0.34 for Gemini Decision-1 and from 0.50 to 0.41 and 0.34 for Perplexity Decider v1.3. Overall Acc@1 falls more gently (Gemini: 0.337, 0.302, 0.272), because at large $K$ more of the targets are places, which decision models handle better than ``new or other unseen location''. For several models (Liquid D1.1 and Liquid D1.2, Cloudflare Clef, TypeSafe Jev-1.14) overall Acc@1 is nearly flat in $K$: the loss in ranking is offset by fewer missed ``new or other unseen location'' answers. One model, OpenAI GPT-6 Luna Decisions, collapses at $K=50$ (from 0.24 to 0.14), the only setting where keys are numbers rather than letters. This suggests a sensitivity to the key format. There is thus no single best $K$. Larger candidate sets reduce the abstention bottleneck by raising retrieval recall, but they lower the absolute accuracy of every model on in-option decisions.

\paragraph{Option order and positional bias} 
Because options are shuffled before keys are assigned, the main files already randomise position. Figure~\ref{fig:posbias} compares, for every model and key position, the number of predictions with the number expected if the model ignored positions. Every model deviates significantly (all $\chi^2$ $p<0.01$, given the sample sizes), but the deviations are small. 
Importantly, this behavior is expected. One of the advantages of using decision models over LLMs is exactly the fact that the order of options does not impact the results. The most over-selected position receives 1.04--1.33 times its expected share, and no model shows the strong first-option preference reported for generative LLMs \cite{zheng2024large,pezeshkpour2024large}. The model with the largest bias, GPT-6 Luna Decisions, avoids the last letters, which may relate to its failure with numeric keys at $K=50$. 
The 2,000-decision order ablation (Table~\ref{tab:order}) study shows that accuracy changes little with the order. For 10 of the 17 models the three orders are within 2.8 points of each other on both files, and the largest gap is 4.5 points (GPT-6 Luna Decisions on \textit{MobSys1-Geo}). The predicted place changes much more often. The other models give the same prediction in all three orders for 69.9\% to 89.0\% of the decisions, and GPT-6 Luna Decisions, which also shows the largest positional bias, only for 47.8\% (\textit{MobSys1-Semantic}) and 55.9\% (\textit{MobSys1-Geo}). Order is thus noise rather than a systematic bias, and order-averaged predictions, which are cheap with decision models, would remove it. 

\begin{table}[t]
\caption{Option order. Consistency is the share of decisions whose predicted place is the same in all orders. Acc@1 is given for each order.}
\label{tab:order}
\scriptsize \setlength{\tabcolsep}{2.2pt}
\resizebox{\linewidth}{!}{%
\begin{tabular}{l|cccc|cccc}
\toprule
 & \multicolumn{4}{c|}{Order, \textit{MobSys1-Semantic}} & \multicolumn{4}{c}{Order, \textit{MobSys1-Geo}} \\
Model & Consistency$\uparrow$ & Acc@1 (1)$\uparrow$ & Acc@1 (2)$\uparrow$ & Acc@1 (3)$\uparrow$ & Consistency$\uparrow$ & Acc@1 (1)$\uparrow$ & Acc@1 (2)$\uparrow$ & Acc@1 (3)$\uparrow$ \\
\midrule
Gemini Decision-1 & 0.732 & 0.292 & 0.302 & 0.276 & 0.830 & 0.476 & 0.454 & 0.476 \\
HeyGen Decision-1 & 0.810 & 0.296 & 0.292 & 0.298 & 0.820 & 0.269 & 0.274 & 0.266 \\
Elephant-1 & 0.826 & 0.282 & 0.290 & 0.274 & 0.886 & 0.396 & 0.370 & 0.378 \\
PPLX Decider v1.3 & 0.868 & 0.266 & 0.270 & 0.258 & 0.838 & 0.400 & 0.394 & 0.406 \\
Morph Reflex & 0.700 & 0.286 & 0.246 & 0.260 & 0.770 & 0.308 & 0.308 & 0.312 \\
Liquid D1.2 Ultra & 0.782 & 0.266 & 0.268 & 0.272 & 0.816 & 0.340 & 0.342 & 0.350 \\
Microsoft Decision-1.1 & 0.736 & 0.260 & 0.240 & 0.248 & 0.784 & 0.446 & 0.444 & 0.448 \\
Drex Max Finance & 0.816 & 0.248 & 0.240 & 0.250 & 0.822 & 0.364 & 0.354 & 0.354 \\
GPT-6 Luna Decisions & 0.478 & 0.250 & 0.274 & 0.266 & 0.566 & 0.330 & 0.332 & 0.286 \\
Liquid D1.1 & 0.790 & 0.233 & 0.229 & 0.236 & 0.770 & 0.393 & 0.398 & 0.390 \\
Groundhog-1 & 0.842 & 0.240 & 0.240 & 0.234 & 0.806 & 0.240 & 0.238 & 0.248 \\
Liquid D1.2 & 0.788 & 0.258 & 0.254 & 0.250 & 0.762 & 0.400 & 0.408 & 0.402 \\
Cloudflare Clef & 0.800 & 0.227 & 0.231 & 0.224 & 0.830 & 0.416 & 0.410 & 0.419 \\
PPLX Decider Flash v1.3 & 0.810 & 0.208 & 0.220 & 0.210 & 0.824 & 0.360 & 0.366 & 0.374 \\
Span-02 & 0.740 & 0.228 & 0.214 & 0.228 & 0.688 & 0.312 & 0.276 & 0.312 \\
Jev-1.14 & 0.814 & 0.224 & 0.210 & 0.212 & 0.850 & 0.242 & 0.252 & 0.248 \\
\bottomrule
\end{tabular}}
\end{table}

\paragraph{Place names.} The naming ablation (Table~\ref{tab:naming}) shows 2,000 \textit{MobSys1-Semantic} decisions twice, once as in the benchmark and once with every place label replaced by a consistent anonymous name (``POI\_1'', ``POI\_2'', \dots) and only distance and visit counts kept as evidence. The anonymous version lowers in-option Acc@1 for every decision model, by 1.0 to 6.8 points. The drop is significant (paired bootstrap, 95\%) for 12 of the 17 models, from 2.2 points for Liquid D1.2 to 6.8 points for PPLX Decider v1.3 (0.422 to 0.354), and not for PPLX Decider Flash v1.3 and Groundhog-1. Over all decisions, 10 models lose between 1.1 and 5.2 points. Elephant-1 is the exception. It gains 5.9 points overall because it chooses the unseen option in 32.4\% of the anonymous decisions instead of 12.2\%, and that option is correct in 38.7\% of this slice. On the decisions where the true place is an option, it loses 5.9 points like the other models. The anonymous version removes the semantic labels together with the visits at the hour, the transitions from the current place, the recency and the area popularity, so the ablation measures these effects jointly and does not isolate the contribution of the labels. It shows that decision models use the information that the full version adds, and that without it most of them lose several points on the decisions they can get right. This is in line with their advantage on the \textit{MobSys1-Semantic} cases that the heuristics miss (Appendix Table~\ref{tab:pool}) and with the different ranking of models on the semantic and the grid track. On \textit{MobSys1-Geo}, where places are grid coordinates, a model must reason from the numeric evidence alone.

\begin{table}[t]
\caption{Place names. The same 2,000 \textit{MobSys1-Semantic} decisions (1,227 of them in-option) with real labels and with anonymous names, for 17 decision models. The anonymous version keeps only distance and visit counts as evidence. $\Delta$ is the paired difference, anonymous minus real.}
\label{tab:naming}
\scriptsize \setlength{\tabcolsep}{5pt}
\resizebox{\linewidth}{!}{%
\begin{tabular}{l|ccc|ccc}
\toprule
 & \multicolumn{3}{c|}{Acc@1, all decisions} & \multicolumn{3}{c}{Acc@1, in-option decisions} \\
Model & Real$\uparrow$ & Anonymous$\uparrow$ & $\Delta$ & Real$\uparrow$ & Anonymous$\uparrow$ & $\Delta$ \\
\midrule
Bison-1 & 0.292 & 0.263 & $-$0.029 & 0.343 & 0.316 & $-$0.027 \\
Gemini Decision-1 & 0.298 & 0.273 & $-$0.025 & 0.427 & 0.381 & $-$0.046 \\
HeyGen Decision-1 & 0.296 & 0.273 & $-$0.023 & 0.335 & 0.293 & $-$0.042 \\
Elephant-1 & 0.267 & 0.326 & +0.059 & 0.325 & 0.266 & $-$0.059 \\
PPLX Decider v1.3 & 0.267 & 0.221 & $-$0.046 & 0.422 & 0.354 & $-$0.068 \\
Morph Reflex & 0.258 & 0.238 & $-$0.019 & 0.376 & 0.316 & $-$0.059 \\
Liquid D1.2 Ultra & 0.256 & 0.225 & $-$0.031 & 0.395 & 0.354 & $-$0.042 \\
Microsoft Decision-1.1 & 0.249 & 0.236 & $-$0.013 & 0.388 & 0.360 & $-$0.028 \\
Drex Max Finance & 0.252 & 0.219 & $-$0.033 & 0.405 & 0.352 & $-$0.053 \\
GPT-6 Luna Decisions & 0.254 & 0.201 & $-$0.052 & 0.382 & 0.320 & $-$0.062 \\
Liquid D1.1& 0.233 & 0.210 & $-$0.023 & 0.383 & 0.341 & $-$0.042 \\
Groundhog-1 & 0.225 & 0.213 & $-$0.011 & 0.338 & 0.323 & $-$0.015 \\
Liquid D1.2 & 0.233 & 0.220 & $-$0.013 & 0.380 & 0.358 & $-$0.022 \\
Cloudflare Clef & 0.227 & 0.204 & $-$0.023 & 0.366 & 0.324 & $-$0.042 \\
PPLX Decider Flash v1.3 & 0.216 & 0.222 & +0.005 & 0.350 & 0.340 & $-$0.010 \\
Span-02 & 0.219 & 0.214 & $-$0.004 & 0.338 & 0.319 & $-$0.019 \\
Jev-1.14 & 0.213 & 0.190 & $-$0.023 & 0.347 & 0.308 & $-$0.039 \\
\bottomrule
\end{tabular}}
\end{table}

\paragraph{Context length.}
Appendix Table~\ref{tab:context} breaks Acc@1 down by the number of records shown in the session context across all 17 decision models. On \textit{MobSys1-Semantic}, accuracy declines modestly on longer sessions (the mean across models drops from 26.1\% at 4--5 records to 24.0\% at 10 records), reflecting higher destination entropy at the end of extended activity bursts rather than model degradation. On \textit{MobSys1-Geo}, by contrast, mean accuracy rises steadily as more of the day's trajectory is revealed—from 28.3\% at a single record to 38.5\% at 13--24 moves—and remains stable up to 25--48 moves (38.2\%). Top models such as Gemini Decision-1 and Microsoft Decision-1.1 peak around 9--16 moves (51.6\% and 49.2\%), while weaker geographic models such as Bison-1 improve monotonically across the day (from 22.4\% to 33.6\%); none of the 17 models degrades sharply with long contexts.

\subsection{Implications of the ablation study}
\label{sec:ablimpl}
The ablations bound what the main results can be attributed to. First, the decision models' ranking is not an artefact of option order as after the positions are randomised the accuracy is stable across orders. In addition, the residual order sensitivity is cheap to remove by averaging over a few permutations. Second, the models do use the content of the options. Removing names generate the higher drop in performances and the cases where decision models beat the heuristics are exactly those where the true place does not follow from simple counts. Third, we found the number of options interacts with abstention. Since decision models rank better than they abstain, they gain relative to a base-rate-aware learner as the candidate stage's recall rises, which happens with larger $K$ or better retrieval.

\section{Discussion and conclusions}
\label{sec:discussion}
We introduced MobSys1-Bench, a benchmark that poses next-location prediction as a choice among $K$ retrieved places with an explicit option for ``none of these'', built with leakage-free candidate pooling on Foursquare and YJMob100K data. Seventeen System One decision models, used zero-shot, rank the available true place well above chance and above every untrained heuristic, but rarely abstain, which a single cross-city threshold largely corrects. These results support decision models as the ranking engine of next-location predictors, and place the remaining challenges in candidate recall and calibrated abstention. 

Concerning the \emph{ranking}, with 20 options built by a realistic, leakage-free retrieval stage, the best models place the true next place first in 43\% (Foursquare) and 63\% (YJMob100K) of the decisions where it is available, and within the top five in 84--86\% of all decisions. They do so without seeing labelled examples from these cities. Every untrained heuristic does worse, including the individual Markov chain and frequency by hour, which encode the regularities behind most of individual mobility \cite{gonzalez2008understanding,song2010limits}. Decision models do better precisely where those regularities are not present, e.g., on moves to places others typically reach from the current place, and on returns that do not follow from the current place (Appendix Table~\ref{tab:pool}). The naming ablation shows that they read the semantics of the options. A train station at 8 a.m.\ on a weekday or a bar at 11 p.m.\ on a Saturday means something to them that a visit count does not capture.

On the \emph{abstention}, the models rarely choose ``none of the above''. However, the models' probabilities nevertheless contain the information needed to abstain. A threshold fitted in one city transfers to another and closes the gap, and the oracle analysis shows that perfect abstention on top of their ranking would reach 0.64 and 0.71 Acc@1. Abstention in decision models therefore looks like a calibration problem, solvable with a small amount of labelled data from any city, rather than a missing capability.

We conclude that, with a sensibly built candidate set, decision models are effective as the ranking engine of a next-location predictor, provided they are paired with a calibrated abstention rule. The generality of this conclusion is bounded by the limitations listed in \S\ref{sec:limitations}.

\subsection{Implications for building mobility prediction systems}

If a decision model is the ranker, the accuracy of the whole system is bounded by the recall of the retrieval stage: 61\% (\textit{MobSys1-Semantic}) and 79\% (\textit{MobSys1-Geo}) at $K=20$. Our pooling procedure is deliberately simple. Retrieval that uses richer signals, such as learned embeddings of places and users, the outputs of trained sequence models \cite{yang2022getnext,luo2021stan} or the place descriptions themselves, would directly raise the performance bounds. Our benchmark makes this trade-off measurable. A new candidate generator can be plugged in and its recall and the downstream accuracy of fixed decision models reported. This separation of retrieval and choice mirrors large recommender systems \cite{covington2016deep}, and it lets each stage be improved, audited and replaced on its own.

In addition, trained next-location models need data from the target city and retraining when the set of places changes. A retrieval stage built on Markov counts and popularity, combined with a decision model, needs only the users' own histories. The one parameter learned in our experiments, the abstention threshold, transferred from New York to Tokyo. This makes the architecture attractive where labelled data are scarce, like in new cities, new services, or the early weeks after a disruption.

Also, decision models return a probability for every option, so their outputs can be scored with proper scoring rules \cite{gneiting2007strictly}, combined with other models, thresholded for abstention as we did, or sampled. Sampling makes them usable as the behavioural core of agent-based simulations and synthetic trajectory generators, a role currently played by mechanistic models \cite{jiang2016timegeo} and, more recently, by generative LLM agents \cite{wang2024large}. Calibration differs widely across models, however (ECE 0.03--0.58). Applications that consume the probabilities, not just the top choice, should select models by NLL and ECE rather than by accuracy, and recalibrate them on held-out data \cite{guo2017calibration}.

The inputs of a decision model are also explainable by construction. Every piece of evidence it receives is a readable line of text, such as a distance, a count or the time since the last visit. Its input can therefore be audited, and features can be removed or perturbed to test what drives a choice, as in our naming ablation. This is harder with end-to-end models that consume raw identifiers.

The same design has consequences for privacy and governance. The decision model sees only a short, derived summary of the user's history and a list of candidate places, not the raw trajectory, and place identities can be anonymised at some cost in accuracy (\S\ref{sec:ablres}). Sending even summaries of individual mobility to a third-party API, however, raises legitimate privacy concerns. Mobility traces are highly identifying, and deployment would require aggregation, local models or contractual and technical safeguards. The benchmark itself uses public, anonymised research datasets \cite{yang2015modeling,yabe2024yjmob}.

\subsection{Implications for evaluation}
Our results also suggest how decision models, and choice-based mobility predictors in general, should be evaluated. First, report ranking and abstention separately. A single accuracy number mixes a model's ability to rank with the base rate of the ``none'' answer, and can obscure strong ranking performance behind low abstention rates. Second, report the recall of the candidate stage alongside any accuracy obtained on a candidate set, since sampled-candidate metrics can be misleading otherwise \cite{krichene2020sampled}. Third, randomise option order and vary key formats: order effects are small for decision models, but not zero, and one model failed when keys changed from letters to numbers. Fourth, evaluate on both semantic and purely geographic data, since the ranking of models changes between the two.

\subsection{Limitations}
\label{sec:limitations}
From a data perspective, the benchmark covers two cities with check-ins and one metropolitan area with gridded traces. Check-ins are sparse and biased towards venues people choose to share \cite{noulas2012mining}, and YJMob100K is a sample of one provider's users at 500\,m and 30-minute resolution. Results may differ for GPS-dense data, other regions, or populations with different mobility patterns.

Concerning candidate pooling, our pooling uses fixed shares and simple statistics. Other generators would produce other candidate sets, with different recall and difficulty, and could change the ranking of models. We release the generator so that this can be tested. Spatial hard negatives almost never retrieve the target, so they shape difficulty rather than recall.

From a model perspective, decision models are proprietary and versioned by their providers. We report identifiers and dates, and we store every response, but the same identifier may serve a different model in the future, and providers disclose little about training data. The texts we build are new, but the underlying public datasets may have been seen in pretraining. We did not tune instructions per model, use few-shot examples, or average over option orders, any of which could improve results.

\section*{Acknowledgment}
B.L. and M.L. acknowledge the partial support of the European Union’s Horizon Europe research and innovation program under grant agreement No. 101120237 (ELIAS). Additionally, B.L. and M.L. were supported by the European Union’s Horizon Europe research and innovation programme under grant No. 101120763 (TANGO), and No. 101297599 (EURO3C).

\bibliographystyle{ACM-Reference-Format}
\bibliography{refs}
\newpage
\appendix

\section{Reproducibility and Implementation Details}
\label{app:repro}

\paragraph{Configuration.} Every step is driven by one configuration file. It contains the seed (20261120), the DeepMove session preset, the YJMob100K day-session split, the candidate sources and their shares, the gravity parameters ($s=1$, $\epsilon=0.25$\,km, $\beta=1$, pool of 500), the recent window, 
the number of profile places (5), the hour window for ``visits around this hour'' ($\pm1$\,h), the $o_\varnothing$ label (``New / Other unseen location''), and the option keys. Instances are frozen with all derived seeds, so a rebuild produces identical files.

\paragraph{Released files.} \textit{MobSys1-Semantic}, \textit{MobSys1-Geo}, their $K=10$ and $K=50$ variants, and the order and naming ablations, each as Parquet (six text columns) and JSONL (numeric features and option provenance). For every model and file, the raw responses are released as one JSON line per instance identifier, containing the probability map, the predicted key, token counts, cost, provider metadata and the complete API response.

\paragraph{Decision model request.} For each decision we send \texttt{\{"model": <id>, "state": <context>\textbackslash n\textbackslash n<query>, "questions": \{"next\_location": \{"type": "choice", "instructions": <fixed text>, "criteria": \{<key>: <option text>, \ldots\}\}\}\}}. The response's \texttt{answers.next\_location.probabilities} gives the distribution. Probabilities are floored at $10^{-6}$ and renormalised.

\paragraph{Baseline hyperparameters.} $o_\varnothing$ pseudo-scores: 1.0 (\texttt{frequency}, \texttt{frequency\_at\_hour}, \texttt{markov}), 0.05 (\texttt{recency}), 0.5 (\texttt{nearest}, \texttt{gravity}). Additive smoothing 0.1. Recency decay 24\,h.

\paragraph{Models evaluated.} \texttt{baseten/groundhog-1}, \texttt{baseten/bison-1}, \texttt{baseten/elephant-1}, \texttt{microsoft/microsoft-decision-1.1}, \texttt{liquid/d1.1}, \texttt{liquid/d1.2}, \texttt{liquid/d1.2-ultra}, \texttt{heygen/heygen-decision-1}, \texttt{perplexity/pplx-decider-flash-v1.3:free}, \texttt{perplexity/pplx-decider-v1.3:free}, \texttt{google/gemini-decision-1}, \texttt{nace-ai/drex-max-finance}, \texttt{morph/reflex}, \texttt{respan/span-02}, \texttt{typesafe/jev-1.14}, \texttt{openai/gpt-6-luna-decisions}, \texttt{cloudflare/clef}.

\section{Extended Results}
\label{app:extended}

\subsection{Full Ranking and Abstention Breakdown}
Table~\ref{tab:null} reports the exact numerical values underlying Figure~\ref{fig:nullsplit} for all 17 decision models at $K=20$, separating in-option ranking accuracy from abstention accuracy, predicted abstention rate, and the threshold-free AUROC of $\hat p(o_\varnothing)$. Across both tracks, the strongest rankers (Gemini Decision-1, Perplexity Decider v1.3, and Microsoft Decision-1.1) achieve high in-option accuracy and discriminative abstention scores (AUROC up to 0.689 on \textit{MobSys1-Semantic} and 0.723 on \textit{MobSys1-Geo}), yet predict $o_\varnothing$ in fewer than 6\% of decisions—confirming that low abstention accuracy stems from probability calibration rather than lack of signal.

\begin{table}[ht]
\caption{Ranking versus abstention at $K=20$. In-option: Acc@1 on decisions whose target is a place. Abstention: Acc@1 on decisions whose target is ``new or other unseen location'' ($o_\varnothing$). Rate: share of all decisions in which $o_\varnothing$ is predicted. AUROC: of $\hat p(o_\varnothing)$ for detecting decisions whose target is $o_\varnothing$. $\uparrow$: higher is better. Bold: best value per column.}
\label{tab:null}
\scriptsize \setlength{\tabcolsep}{4pt}
\resizebox{\linewidth}{!}{%
\begin{tabular}{l|cccc|cccc}
\toprule
 & \multicolumn{4}{c|}{\textit{MobSys1-Semantic} ($o_\varnothing$ correct in 39.4\%)} & \multicolumn{4}{c}{\textit{MobSys1-Geo} ($o_\varnothing$ correct in 21.0\%)} \\
Model & In-option$\uparrow$ & Abstention$\uparrow$ & Rate & AUROC$\uparrow$ & In-option$\uparrow$ & Abstention$\uparrow$ & Rate & AUROC$\uparrow$ \\
\midrule
Bison-1 & 0.334 & \textbf{0.252} & 0.167 & 0.644 & 0.390 & 0.018 & 0.008 & 0.694 \\
Gemini Decision-1 & \textbf{0.429} & 0.095 & 0.060 & 0.682 & \textbf{0.631} & 0.023 & 0.007 & 0.715 \\
HeyGen Decision-1 & 0.335 & 0.235 & 0.156 & 0.667 & 0.339 & 0.006 & 0.003 & 0.682 \\
Elephant-1 & 0.337 & 0.184 & 0.121 & 0.645 & 0.505 & \textbf{0.076} & 0.034 & 0.697 \\
PPLX Decider v1.3 & 0.411 & 0.033 & 0.019 & \textbf{0.689} & 0.552 & 0.000 & 0.000 & \textbf{0.723} \\
Morph Reflex & 0.371 & 0.087 & 0.052 & 0.674 & 0.425 & 0.000 & 0.000 & 0.717 \\
Liquid D1.2 Ultra & 0.397 & 0.045 & 0.026 & 0.684 & 0.453 & 0.006 & 0.002 & 0.708 \\
Microsoft Decision-1.1 & 0.387 & 0.031 & 0.019 & 0.686 & 0.603 & 0.002 & 0.001 & 0.668 \\
Drex Max Finance & 0.397 & 0.012 & 0.007 & 0.653 & 0.503 & 0.000 & 0.000 & 0.706 \\
GPT-6 Luna Decisions & 0.358 & 0.061 & 0.038 & 0.624 & 0.441 & 0.006 & 0.002 & 0.625 \\
Liquid D1.1 & 0.383 & 0.003 & 0.002 & 0.686 & 0.498 & 0.000 & 0.000 & 0.712 \\
Groundhog-1 & 0.342 & 0.055 & 0.034 & 0.682 & 0.353 & 0.003 & 0.001 & 0.702 \\
Liquid D1.2 & 0.377 & 0.001 & 0.000 & 0.682 & 0.534 & 0.000 & 0.000 & 0.715 \\
Cloudflare Clef & 0.366 & 0.014 & 0.007 & 0.682 & 0.526 & 0.001 & 0.000 & 0.716 \\
PPLX Decider Flash v1.3 & 0.361 & 0.009 & 0.005 & 0.670 & 0.469 & 0.002 & 0.001 & 0.698 \\
Span-02 & 0.343 & 0.032 & 0.018 & 0.647 & 0.396 & 0.002 & 0.001 & 0.682 \\
Jev-1.14 & 0.335 & 0.001 & 0.000 & 0.627 & 0.320 & 0.000 & 0.000 & 0.607 \\
\bottomrule
\end{tabular}}
\end{table}

\subsection{Full Calibration Curves}
\begin{figure}[ht]
\centering
\includegraphics[width=0.8\linewidth]{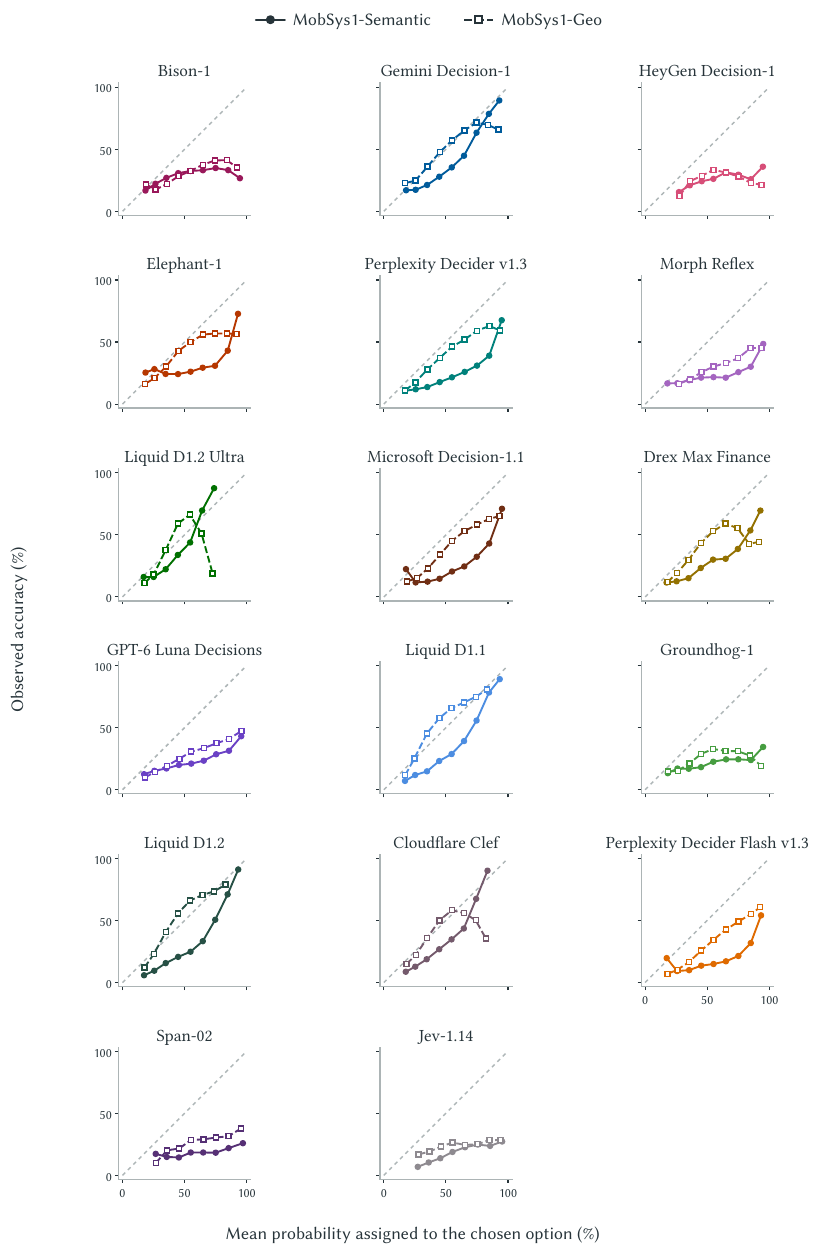}
\caption{\textbf{Reliability diagrams for all 17 decision models at $K=20$.}
Each panel compares mean predicted confidence against observed top-1 accuracy across 10-percentage-point bins (minimum 30 decisions per bin) on \textit{MobSys1-Semantic} and \textit{MobSys1-Geo}. The dashed diagonal indicates perfect calibration; points below the diagonal indicate overconfidence.}
\label{fig:reliability_all_curves}
\end{figure}

Figure~\ref{fig:reliability_all_curves} extends Figure~\ref{fig:reliability} to all 17 evaluated decision models on both tracks. Calibration separates the models into two distinct regimes: models such as Gemini Decision-1, Liquid D1.2 Ultra, and Cloudflare Clef track the diagonal closely (especially on \textit{MobSys1-Geo}), whereas models such as Span-02, HeyGen Decision-1, and Jev-1.14 concentrate probability mass in high-confidence bins ($>0.8$) while achieving much lower empirical accuracy, driving their high ECE and NLL in Table~\ref{tab:main}.

\subsection{In-Option Accuracy by Candidate Retrieval Source}
Table~\ref{tab:pool} breaks down in-option Acc@1 by the pooling source that retrieved the ground-truth destination. While individual Markov transitions account for the majority of retrievable targets (70.3\% on \textit{MobSys1-Semantic} and 85.7\% on \textit{MobSys1-Geo}), the relative advantage of decision models over frequency and Markov heuristics is largest on non-sequential targets retrieved by the collective Markov chain and personal history on \textit{MobSys1-Semantic}, where venue semantics help disambiguate plausible moves.

\begin{table}[ht]
\caption{In-option Acc@1 broken down by the candidate source that retrieved the true destination at $K=20$. For all decision models and baselines, $o_\varnothing$ is discarded before taking the argmax over the $K-1$ candidate places. The first row reports each source's share of in-option decisions; spatial attractiveness candidates retrieve the target in fewer than 0.5\% of decisions and are omitted. Bold: best value per column.}
\label{tab:pool}
\scriptsize \setlength{\tabcolsep}{3.5pt}
\resizebox{\linewidth}{!}{%
\begin{tabular}{ll|ccc|ccc}
\toprule
 &  & \multicolumn{3}{c|}{\textit{MobSys1-Semantic}} & \multicolumn{3}{c}{\textit{MobSys1-Geo}} \\
 & Model & individual Markov & collective Markov & historical & individual Markov & collective Markov & historical \\
\midrule
 & share of decisions & 70.3\% & 9.0\% & 20.1\% & 85.7\% & 4.4\% & 9.6\% \\
\midrule
\multirow{17}{*}{\rotatebox[origin=c]{90}{Decision models (zero-shot)}}
 & Gemini Decision-1 & \textbf{0.547} & 0.117 & 0.199 & \textbf{0.692} & 0.098 & 0.363 \\
 & Perplexity Decider v1.3 & 0.506 & 0.134 & \textbf{0.230} & 0.603 & 0.117 & 0.312 \\
 & Liquid D1.2 Ultra & 0.486 & 0.139 & 0.224 & 0.508 & 0.078 & 0.150 \\
 & Drex Max Finance & 0.485 & 0.138 & 0.226 & 0.554 & 0.090 & 0.255 \\
 & Microsoft Decision-1.1 & 0.484 & 0.129 & 0.190 & 0.657 & 0.091 & 0.379 \\
 & Liquid D1.1 & 0.470 & 0.154 & 0.192 & 0.550 & 0.118 & 0.225 \\
 & Liquid D1.2 & 0.466 & 0.133 & 0.189 & 0.588 & 0.100 & 0.266 \\
 & Morph Reflex & 0.465 & 0.142 & 0.183 & 0.473 & 0.070 & 0.176 \\
 & Cloudflare Clef & 0.449 & 0.158 & 0.185 & 0.576 & 0.085 & 0.297 \\
 & GPT-6 Luna Decisions & 0.456 & 0.099 & 0.168 & 0.482 & 0.096 & 0.242 \\
 & Perplexity Decider Flash v1.3 & 0.449 & 0.113 & 0.178 & 0.504 & \textbf{0.121} & 0.324 \\
 & Bison-1 & 0.436 & 0.134 & 0.205 & 0.427 & 0.073 & 0.218 \\
 & Elephant-1 & 0.444 & 0.134 & 0.162 & 0.554 & 0.092 & 0.320 \\
 & HeyGen Decision-1 & 0.433 & 0.155 & 0.187 & 0.376 & 0.059 & 0.159 \\
 & Groundhog-1 & 0.420 & 0.148 & 0.190 & 0.384 & 0.074 & 0.215 \\
 & Span-02 & 0.416 & 0.158 & 0.189 & 0.437 & 0.072 & 0.202 \\
 & Jev-1.14 & 0.397 & 0.188 & 0.194 & 0.350 & 0.054 & 0.186 \\
\midrule
\multirow{7}{*}{\rotatebox[origin=c]{90}{Heuristics}}
 & Frequency at hour & 0.507 & 0.063 & 0.123 & 0.648 & 0.077 & \textbf{0.380} \\
 & Markov & 0.498 & 0.022 & 0.046 & 0.638 & 0.031 & 0.137 \\
 & Frequency & 0.450 & 0.033 & 0.049 & 0.509 & 0.030 & 0.190 \\
 & Recency & 0.161 & 0.221 & 0.138 & 0.000 & 0.000 & 0.000 \\
 & Nearest & 0.148 & 0.197 & 0.128 & 0.000 & 0.000 & 0.000 \\
 & Gravity & 0.144 & \textbf{0.223} & 0.022 & 0.010 & 0.019 & 0.001 \\
 & Uniform & 0.000 & 0.000 & 0.000 & 0.000 & 0.000 & 0.000 \\
\bottomrule
\end{tabular}}
\end{table}

\subsection{API Cost--Accuracy Trade-off}
\begin{figure}[ht]
\centering
\includegraphics[width=.9\linewidth]{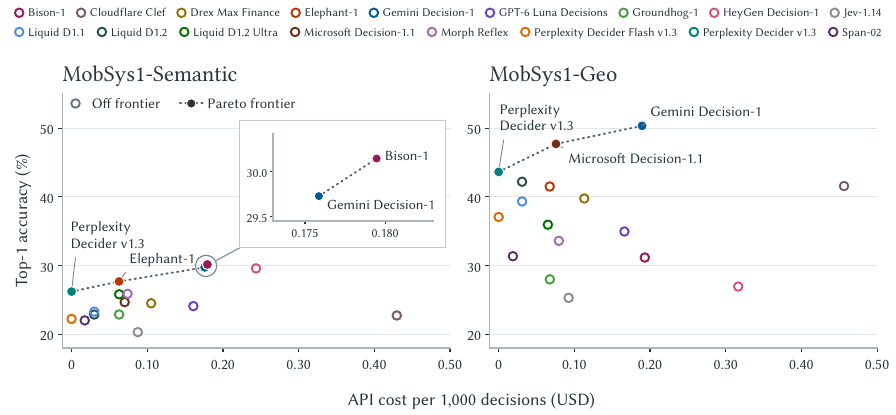}
\caption{\textbf{Top-1 accuracy versus API cost at $K=20$.}
Each colour identifies one of the 17 decision models evaluated on
MobSys1-Semantic (Foursquare check-ins in New York and Tokyo) and
MobSys1-Geo (YJMob100K trajectories). Cost is the recorded API charge
in USD per 1,000 decisions. Within each dataset, the dotted line
connects the filled circles on the observed Pareto frontier, where
gaining accuracy requires a higher cost. The inset separates Gemini
Decision-1 and Bison-1 on MobSys1-Semantic, where their top-1
accuracies are 29.73\% and 30.15\%, respectively.}
\label{fig:cost}
\end{figure}

Figure~\ref{fig:cost} relates top-1 accuracy to recorded API cost per 1,000 decisions across all 17 decision models at $K=20$. All evaluated models cost under \$0.46 per 1,000 decisions, and higher API cost does not consistently translate into higher accuracy. On \textit{MobSys1-Semantic}, the empirical Pareto frontier is spanned by Perplexity Decider v1.3 (free), Elephant-1 (\$0.07/1k), Gemini Decision-1, and Bison-1 ($\approx$\$0.18/1k); on \textit{MobSys1-Geo}, it is spanned by Perplexity Decider v1.3, Microsoft Decision-1.1 (\$0.08/1k), and Gemini Decision-1.

\subsection{Weekday versus Weekend Accuracy}
Table~\ref{tab:mobsys-weekend-full} reports the full weekday--weekend breakdown on \textit{MobSys1-Semantic} for all 17 decision models and seven heuristic baselines. Models that abstain more readily (Bison-1, HeyGen Decision-1, Elephant-1) exhibit the smallest weekend drops ($-$4.1 to $-$7.7~pp), whereas models with near-zero abstention rates lose 12--13 percentage points on weekends.

\begin{table*}[t]
  \centering
  \caption{\textbf{Weekday and weekend accuracy for all methods on MobSys1-Semantic at $K=20$.}
    Weekday and weekend columns report Acc@1 in percent. $\Delta$ is weekend minus weekday Acc@1 in percentage points, computed before rounding.
    Day type follows the local query date. All methods use the same decisions within each subset.
    Bold marks the largest value in each column, including the largest signed $\Delta$.}
  \label{tab:mobsys-weekend-full}
  \footnotesize
  \setlength{\tabcolsep}{2.05pt}
  \renewcommand{\arraystretch}{1.11}
  \begin{tabular*}{\linewidth}{@{\extracolsep{\fill}}lrrr@{\hspace{0.85em}}rrr@{\hspace{0.85em}}rrr@{}}
    \toprule
     & \multicolumn{3}{c}{\textbf{MobSys1-Semantic}} & \multicolumn{3}{c}{\textbf{New York}} & \multicolumn{3}{c}{\textbf{Tokyo}} \\
    \cmidrule(lr){2-4}\cmidrule(lr){5-7}\cmidrule(l){8-10}
    Method & Weekday & Weekend & $\Delta$ (pp) & Weekday & Weekend & $\Delta$ (pp) & Weekday & Weekend & $\Delta$ (pp) \\
    \emph{Decisions} & 7,856 & 2,828 &  & 2,193 & 711 &  & 5,663 & 2,117 &  \\
    \midrule
    \multicolumn{10}{@{}l}{\emph{Decision models}} \\
    Bison-1 & 31.2 & \textbf{27.1} & \ensuremath{-}4.1 & \textbf{37.5} & \textbf{35.7} & \ensuremath{-}1.8 & 28.8 & \textbf{24.2} & \ensuremath{-}4.6 \\
    Cloudflare Clef & 25.9 & 13.9 & \ensuremath{-}12.0 & 31.5 & 21.4 & \ensuremath{-}10.1 & 23.8 & 11.4 & \ensuremath{-}12.4 \\
    Drex Max Finance & 28.0 & 14.7 & \ensuremath{-}13.3 & 32.8 & 21.0 & \ensuremath{-}11.9 & 26.1 & 12.7 & \ensuremath{-}13.5 \\
    Elephant-1 & 29.7 & 22.0 & \ensuremath{-}7.7 & 34.9 & 29.0 & \ensuremath{-}5.9 & 27.7 & 19.7 & \ensuremath{-}8.0 \\
    Gemini Decision-1 & \textbf{32.2} & 22.9 & \ensuremath{-}9.3 & 37.1 & 30.5 & \ensuremath{-}6.6 & \textbf{30.3} & 20.4 & \ensuremath{-}9.9 \\
    GPT-6 Luna Decisions & 26.2 & 18.1 & \ensuremath{-}8.1 & 31.6 & 24.6 & \ensuremath{-}7.0 & 24.1 & 15.9 & \ensuremath{-}8.2 \\
    Groundhog-1 & 25.2 & 16.4 & \ensuremath{-}8.7 & 31.4 & 24.9 & \ensuremath{-}6.5 & 22.8 & 13.6 & \ensuremath{-}9.2 \\
    HeyGen Decision-1 & 31.0 & 25.5 & \ensuremath{-}5.5 & 35.8 & 31.1 & \ensuremath{-}4.8 & 29.2 & 23.7 & \ensuremath{-}5.5 \\
    Jev-1.14 & 23.6 & 11.1 & \ensuremath{-}12.5 & 29.7 & 15.5 & \ensuremath{-}14.3 & 21.2 & 9.6 & \ensuremath{-}11.7 \\
    Liquid D1.1 & 26.7 & 13.8 & \ensuremath{-}12.9 & 32.0 & 20.1 & \ensuremath{-}11.9 & 24.6 & 11.7 & \ensuremath{-}12.9 \\
    Liquid D1.2 & 26.2 & 13.5 & \ensuremath{-}12.8 & 32.1 & 19.7 & \ensuremath{-}12.4 & 24.0 & 11.4 & \ensuremath{-}12.6 \\
    Liquid D1.2 Ultra & 29.1 & 16.7 & \ensuremath{-}12.4 & 34.3 & 24.8 & \ensuremath{-}9.6 & 27.1 & 14.0 & \ensuremath{-}13.1 \\
    Microsoft Decision-1.1 & 27.9 & 15.7 & \ensuremath{-}12.2 & 33.2 & 23.2 & \ensuremath{-}9.9 & 25.9 & 13.2 & \ensuremath{-}12.7 \\
    Morph Reflex & 28.3 & 19.0 & \ensuremath{-}9.3 & 34.6 & 27.1 & \ensuremath{-}7.5 & 25.9 & 16.3 & \ensuremath{-}9.6 \\
    Perplexity Decider Flash v1.3 & 25.8 & 12.4 & \ensuremath{-}13.4 & 30.8 & 19.4 & \ensuremath{-}11.4 & 23.8 & 10.0 & \ensuremath{-}13.8 \\
    Perplexity Decider v1.3 & 29.5 & 16.9 & \ensuremath{-}12.6 & 33.5 & 24.9 & \ensuremath{-}8.6 & 28.0 & 14.3 & \ensuremath{-}13.7 \\
    Span-02 & 24.8 & 14.4 & \ensuremath{-}10.4 & 31.1 & 21.7 & \ensuremath{-}9.5 & 22.3 & 11.9 & \ensuremath{-}10.4 \\
    \midrule
    \multicolumn{10}{@{}l}{\emph{Heuristic baselines}} \\
    Frequency & 22.0 & 13.9 & \ensuremath{-}8.1 & 21.3 & 15.9 & \ensuremath{-}5.4 & 22.3 & 13.3 & \ensuremath{-}9.0 \\
    Frequency at hour & 27.0 & 15.5 & \ensuremath{-}11.5 & 31.1 & 20.3 & \ensuremath{-}10.8 & 25.4 & 13.8 & \ensuremath{-}11.6 \\
    Gravity & 10.9 & 7.7 & \ensuremath{-}3.2 & 14.5 & 11.5 & \ensuremath{-}3.0 & 9.5 & 6.5 & \ensuremath{-}3.0 \\
    Individual Markov & 27.1 & 21.1 & \ensuremath{-}6.0 & 26.6 & 21.5 & \ensuremath{-}5.1 & 27.3 & 21.0 & \ensuremath{-}6.3 \\
    Nearest & 10.9 & 6.8 & \ensuremath{-}4.1 & 10.9 & 7.5 & \ensuremath{-}3.4 & 10.9 & 6.6 & \ensuremath{-}4.3 \\
    Recency & 10.9 & 6.7 & \ensuremath{-}4.2 & 10.9 & 7.0 & \ensuremath{-}3.9 & 10.8 & 6.6 & \ensuremath{-}4.3 \\
    Uniform & 4.5 & 4.7 & \textbf{+0.2} & 4.7 & 5.2 & \textbf{+0.6} & 4.4 & 4.5 & \textbf{+0.1} \\
    \bottomrule
  \end{tabular*}
\end{table*}

\clearpage
\section{Extended Sensitivity Analyses and Ablations}
\label{app:ablations}

\subsection{Per-City Coverage and Accuracy Across Candidate Pool Sizes}
Table~\ref{app:kexp} reports the full breakdown of candidate-set coverage, in-option Acc@1, and overall Acc@1 at $K \in \{10, 20, 50\}$ separately for New York and Tokyo. Two patterns stand out: first, every model scores 6--10 percentage points higher in New York than in Tokyo despite virtually identical candidate coverage; second, expanding $K$ from 10 to 50 raises coverage by roughly 25 points while steadily lowering in-option accuracy, with GPT-6 Luna Decisions suffering a sharp drop at $K=50$ when option keys switch from letters to numbers.

\begin{table*}[htp]
  \centering
  \caption{\textbf{Candidate-set coverage and top-1 accuracy by decision model on MobSys1-Semantic.}
    All rates are percentages. Coverage is the share of decisions with the observed destination in the list.
    Acc@1 is reported both for listed destinations and overall, including correct \emph{Other} responses.
    Each model uses the same $n$ decisions within each city at $K=10,20,50$, matched to its $K=50$ run. The matched sample can differ across models. At $K=50$, options use numeric keys.
    Bold marks the highest unrounded value within each city, metric and $K$.}
  \label{app:kexp}
  \footnotesize
  \setlength{\tabcolsep}{2.05pt}
  \renewcommand{\arraystretch}{1.02}
  \newcommand{\MobAcrossCities}[1]{\raisebox{-0.51\baselineskip}[0pt][0pt]{#1}}
  \begin{tabular*}{\linewidth}{@{\extracolsep{\fill}}llr@{\hspace{.7em}}rrr@{\hspace{.7em}}rrr@{\hspace{.7em}}rrr@{}}
    \toprule
    & & & \multicolumn{3}{c}{Coverage} & \multicolumn{3}{c}{Acc@1 if listed} & \multicolumn{3}{c}{Overall Acc@1} \\
    \cmidrule(lr){4-6}\cmidrule(lr){7-9}\cmidrule(l){10-12}
    Model & City & $n$ & 10 & 20 & 50 & 10 & 20 & 50 & 10 & 20 & 50 \\
    \midrule
    \MobAcrossCities{Bison-1} & New York & 622 & \textbf{50.0} & 62.1 & 74.8 & 52.4 & 44.3 & 37.4 & \textbf{42.3} & \textbf{36.0} & \textbf{31.7} \\
     & Tokyo & 1,748 & \textbf{50.3} & 61.1 & 74.0 & 34.8 & 30.8 & 25.7 & 31.8 & 27.4 & 23.1 \\
    \addlinespace[2pt]
    \MobAcrossCities{Cloudflare Clef} & New York & 386 & 48.7 & 60.4 & 73.1 & 52.1 & 41.6 & 32.3 & 27.7 & 25.4 & 23.6 \\
     & Tokyo & 1,101 & 49.4 & 60.9 & 73.3 & 41.2 & 33.9 & 29.7 & 21.3 & 21.2 & 22.0 \\
    \addlinespace[2pt]
    \MobAcrossCities{Drex Max Finance} & New York & 544 & 49.1 & 61.6 & 74.4 & 56.9 & 46.9 & 38.0 & 29.8 & 29.2 & 28.5 \\
     & Tokyo & 1,553 & 49.7 & 60.5 & 73.7 & 43.7 & 37.2 & 31.0 & 23.2 & 22.9 & 23.1 \\
    \addlinespace[2pt]
    \MobAcrossCities{Elephant-1} & New York & 779 & 49.2 & 61.9 & 74.6 & 51.2 & 40.0 & 32.9 & 36.3 & 31.8 & 29.4 \\
     & Tokyo & 2,212 & 50.1 & \textbf{61.4} & 74.5 & 38.5 & 30.2 & 24.9 & 29.0 & 25.6 & 23.4 \\
    \addlinespace[2pt]
    \MobAcrossCities{Gemini Decision-1} & New York & 797 & 48.9 & 61.6 & 74.5 & 58.7 & \textbf{50.7} & 39.6 & 38.3 & 35.3 & 31.1 \\
     & Tokyo & 2,241 & 50.1 & 61.4 & 74.4 & \textbf{48.6} & \textbf{40.6} & \textbf{32.5} & \textbf{32.1} & \textbf{28.4} & \textbf{25.8} \\
    \addlinespace[2pt]
    \MobAcrossCities{GPT-6 Luna Decisions} & New York & 728 & 49.2 & 61.7 & 74.7 & 53.1 & 44.5 & 17.1 & 30.2 & 30.4 & 14.1 \\
     & Tokyo & 2,047 & 49.7 & 60.8 & 74.1 & 38.8 & 31.8 & 16.6 & 23.8 & 21.7 & 13.5 \\
    \addlinespace[2pt]
    \MobAcrossCities{Groundhog-1} & New York & 733 & 49.2 & 61.7 & 74.8 & 52.9 & 44.5 & 35.9 & 32.1 & 29.5 & 27.8 \\
     & Tokyo & 2,064 & 49.7 & 60.8 & 74.2 & 36.6 & 30.3 & 25.1 & 22.7 & 20.7 & 19.9 \\
    \addlinespace[2pt]
    \MobAcrossCities{HeyGen Decision-1} & New York & 576 & 49.7 & 62.2 & 74.8 & 50.7 & 42.7 & 38.5 & 38.9 & 34.4 & 31.6 \\
     & Tokyo & 1,595 & 49.8 & 60.5 & 73.6 & 35.0 & 30.1 & 28.5 & 31.1 & 27.6 & 23.8 \\
    \addlinespace[2pt]
    \MobAcrossCities{Jev-1.14} & New York & 905 & 49.5 & \textbf{62.4} & 75.5 & 50.7 & 40.5 & 33.2 & 25.4 & 25.4 & 25.1 \\
     & Tokyo & 2,488 & 49.5 & 61.2 & \textbf{74.5} & 37.7 & 29.7 & 24.2 & 18.7 & 18.2 & 18.0 \\
    \addlinespace[2pt]
    \MobAcrossCities{Liquid D1.1} & New York & 837 & 49.1 & 61.9 & 74.8 & 56.4 & 46.5 & 37.5 & 28.3 & 28.9 & 28.1 \\
     & Tokyo & 2,324 & 49.8 & 61.4 & 74.4 & 41.2 & 35.6 & 28.4 & 20.7 & 22.0 & 21.1 \\
    \addlinespace[2pt]
    \MobAcrossCities{Liquid D1.2} & New York & 745 & 48.7 & 61.3 & 74.4 & 59.0 & 48.4 & 35.9 & 29.1 & 29.7 & 26.7 \\
     & Tokyo & 2,112 & 49.9 & 61.0 & 74.2 & 41.8 & 35.1 & 28.3 & 20.9 & 21.4 & 21.0 \\
    \addlinespace[2pt]
    \MobAcrossCities{Liquid D1.2 Ultra} & New York & 757 & 49.1 & 61.8 & 74.6 & 56.7 & 46.2 & 38.1 & 33.8 & 30.4 & 29.1 \\
     & Tokyo & 2,157 & 50.0 & 61.2 & 74.4 & 41.8 & 36.1 & 30.5 & 25.6 & 23.5 & 23.3 \\
    \addlinespace[2pt]
    \MobAcrossCities{Microsoft Decision-1.1} & New York & 692 & 49.7 & 62.0 & 74.7 & 58.4 & 47.3 & \textbf{41.6} & 36.0 & 30.6 & 31.1 \\
     & Tokyo & 1,945 & 49.9 & 61.0 & 74.2 & 41.5 & 35.5 & 30.6 & 26.2 & 22.7 & 23.1 \\
    \addlinespace[2pt]
    \MobAcrossCities{Morph Reflex} & New York & 596 & 49.5 & 62.1 & 74.7 & 54.2 & 45.9 & 40.2 & 36.2 & 32.4 & 31.4 \\
     & Tokyo & 1,667 & 49.8 & 60.6 & 73.7 & 38.7 & 33.6 & 28.4 & 26.3 & 23.5 & 22.4 \\
    \addlinespace[2pt]
    \MobAcrossCities{Perplexity Decider Flash v1.3} & New York & 2,904 & 48.8 & 61.5 & \textbf{75.6} & 55.2 & 44.8 & 37.1 & 31.1 & 28.0 & 28.1 \\
     & Tokyo & 7,780 & 48.3 & 60.2 & 73.0 & 40.1 & 32.8 & 27.7 & 21.9 & 20.1 & 20.2 \\
    \addlinespace[2pt]
    \MobAcrossCities{Perplexity Decider v1.3} & New York & 2,904 & 48.8 & 61.5 & \textbf{75.6} & \textbf{60.2} & 49.0 & 40.0 & 33.8 & 31.4 & 30.9 \\
     & Tokyo & 7,780 & 48.3 & 60.2 & 73.0 & 46.8 & 38.1 & 31.9 & 26.3 & 24.3 & 23.8 \\
    \addlinespace[2pt]
    \MobAcrossCities{Span-02} & New York & 622 & \textbf{50.0} & 62.1 & 74.8 & 55.9 & 43.0 & 35.7 & 31.2 & 28.5 & 27.2 \\
     & Tokyo & 1,747 & \textbf{50.3} & 61.1 & 74.0 & 37.4 & 30.2 & 24.0 & 20.8 & 19.6 & 18.3 \\
    \bottomrule
  \end{tabular*}
\end{table*}

\subsection{Positional Bias Across Option Keys}
\begin{figure}[H]
\centering
\includegraphics[width=0.95\linewidth]{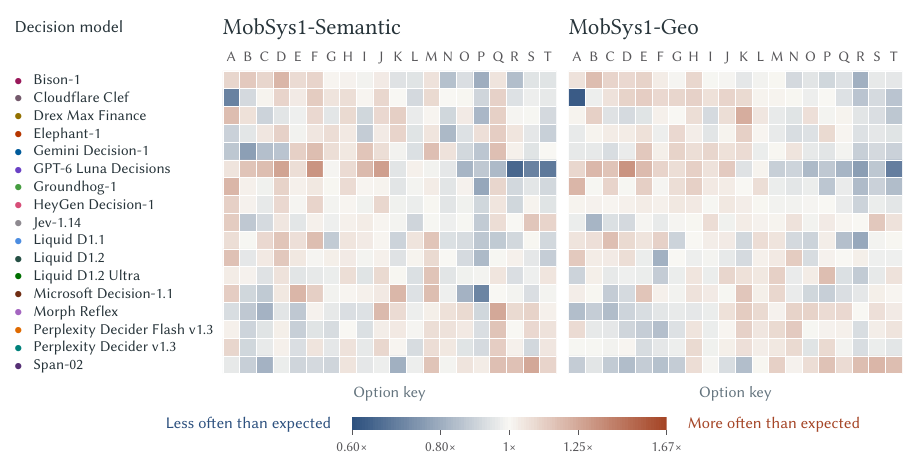}
\caption{\textbf{Positional bias in option selection at $K=20$.}
Each cell shows the observed-to-expected selection ratio for one option key and model.
The observed count includes every selection of that key, including incorrect predictions.
The expected count is the number of times the same key labels the true target after shuffling, counted over the same decisions.
This empirical reference accounts for chance differences in how often the shuffled targets receive each key.
Ratios below and above 1 indicate less and more frequent selection than expected, respectively.
Both datasets use the same logarithmic colour scale.}
\label{fig:posbias}
\end{figure}

Figure~\ref{fig:posbias} shows the full observed-to-expected selection ratio across all 20 keys (A--T) for every model. Most models stay close to $1\times$ across the entire alphabet, confirming that set-based decision architectures avoid the strong primacy bias typical of generative LLMs. The clearest outlier is GPT-6 Luna Decisions, which under-selects the final keys (R--T) on both tracks, alongside a mild under-selection of key A by Cloudflare Clef.

\subsection{Accuracy by Session Context Length}
Table~\ref{tab:context} stratifies Acc@1 by the number of preceding records shown in the session context. On \textit{MobSys1-Semantic}, both decision models and the Markov baseline decline slightly on longer sessions, reflecting higher destination entropy at the end of extended activity bursts. On \textit{MobSys1-Geo}, accuracy remains stable across daily sequences of up to 48 moves, with Bison-1 improving steadily as more of the day's trajectory is revealed.

\begin{table*}[ht]
  \centering
  \caption{\textbf{Top-1 accuracy by observed session context length at $K=20$.}
    Column headings give the number of records shown from the current session, including the current location once.
    Records are Foursquare check-ins on MobSys1-Semantic and arrivals in 500~m grid cells on MobSys1-Geo.
    Values are Acc@1 percentages on the same decisions for all 17 models within each column.
    Bold marks the highest accuracy per column. The last row gives the unweighted mean across models.
    Bins group different decisions by their observed context length.}
  \label{tab:context}
  \footnotesize
  \setlength{\tabcolsep}{2.15pt}
  \renewcommand{\arraystretch}{1.16}
  \begin{tabular*}{\linewidth}{@{\extracolsep{\fill}}lrrrr@{\hspace{1.05em}}rrrrrrr@{}}
    \toprule
     & \multicolumn{4}{c}{\textbf{MobSys1-Semantic}} & \multicolumn{7}{c}{\textbf{MobSys1-Geo}} \\
    \cmidrule(lr){2-5}\cmidrule(l){6-12}
    Model & 4--5 & 6--7 & 8--9 & 10 & 1 & 2--4 & 5--8 & 9--12 & 13--16 & 17--24 & 25--48 \\
    \emph{Decisions} & 2,910 & 1,731 & 1,134 & 4,909 & 540 & 3,826 & 10,016 & 11,182 & 8,599 & 8,029 & 1,301 \\
    \midrule
    Bison-1 & \textbf{33.5} & 32.2 & 29.5 & 27.6 & 22.4 & 25.7 & 29.2 & 31.9 & 32.8 & 33.6 & 33.3 \\
    Cloudflare Clef & 23.5 & 22.3 & 24.1 & 22.1 & 29.6 & 35.1 & 41.2 & 43.2 & 43.2 & 42.2 & 39.4 \\
    Drex Max Finance & 24.5 & 23.8 & 25.1 & 24.6 & 29.3 & 33.2 & 38.0 & 40.4 & 41.9 & 41.8 & 43.0 \\
    Elephant-1 & 31.1 & 29.9 & 28.0 & 24.8 & 33.3 & 40.3 & 42.1 & 42.4 & 42.4 & 40.4 & 37.5 \\
    Gemini Decision-1 & 30.0 & 29.8 & \textbf{30.2} & \textbf{29.4} & \textbf{37.6} & \textbf{48.1} & \textbf{50.3} & \textbf{50.8} & \textbf{51.6} & \textbf{50.5} & \textbf{48.0} \\
    GPT-6 Luna Decisions & 25.6 & 24.1 & 23.5 & 23.3 & 30.7 & 30.2 & 34.4 & 35.7 & 36.8 & 35.5 & 32.3 \\
    Groundhog-1 & 24.1 & 23.7 & 22.8 & 21.8 & 21.5 & 24.1 & 26.1 & 28.8 & 28.6 & 30.5 & 30.1 \\
    HeyGen Decision-1 & 33.3 & \textbf{32.6} & 27.6 & 26.8 & 26.5 & 25.3 & 26.9 & 27.4 & 26.9 & 27.0 & 28.1 \\
    Jev-1.14 & 21.5 & 21.2 & 20.4 & 19.3 & 21.1 & 21.5 & 23.9 & 26.1 & 26.4 & 26.5 & 26.7 \\
    Liquid D1.1 & 24.1 & 23.8 & 23.0 & 22.7 & 31.3 & 34.5 & 38.2 & 39.5 & 40.9 & 41.1 & 42.1 \\
    Liquid D1.2 & 23.7 & 23.2 & 23.0 & 22.2 & 32.4 & 36.8 & 40.8 & 42.8 & 44.0 & 44.1 & 43.9 \\
    Liquid D1.2 Ultra & 26.0 & 25.4 & 27.4 & 25.5 & 28.1 & 31.8 & 34.1 & 36.0 & 37.0 & 38.5 & 42.0 \\
    Microsoft Decision-1.1 & 25.9 & 24.9 & 25.5 & 23.7 & 36.1 & 43.8 & 48.1 & 49.2 & 48.7 & 47.2 & 44.5 \\
    Morph Reflex & 26.8 & 27.7 & 26.3 & 24.6 & 20.4 & 25.3 & 30.2 & 34.5 & 36.4 & 37.5 & 40.0 \\
    Perplexity Decider Flash v1.3 & 22.2 & 20.7 & 24.2 & 22.3 & 29.1 & 31.2 & 36.3 & 38.4 & 38.3 & 38.2 & 37.2 \\
    Perplexity Decider v1.3 & 25.9 & 25.9 & 26.5 & 26.4 & 33.1 & 37.1 & 42.3 & 44.7 & 45.4 & 45.3 & 46.1 \\
    Span-02 & 22.5 & 22.6 & 22.0 & 21.5 & 17.8 & 25.4 & 29.5 & 32.1 & 32.3 & 34.6 & 35.8 \\
    \midrule
    \emph{Mean across models} & 26.1 & 25.5 & 25.2 & 24.0 & 28.3 & 32.3 & 36.0 & 37.9 & 38.5 & 38.5 & 38.2 \\
    \bottomrule
  \end{tabular*}
\end{table*}

\clearpage
\section{Spatial Error Atlas}
\label{app:spatial}

\begin{figure}[H]
\centering
\includegraphics[page=1,width=0.8\linewidth]{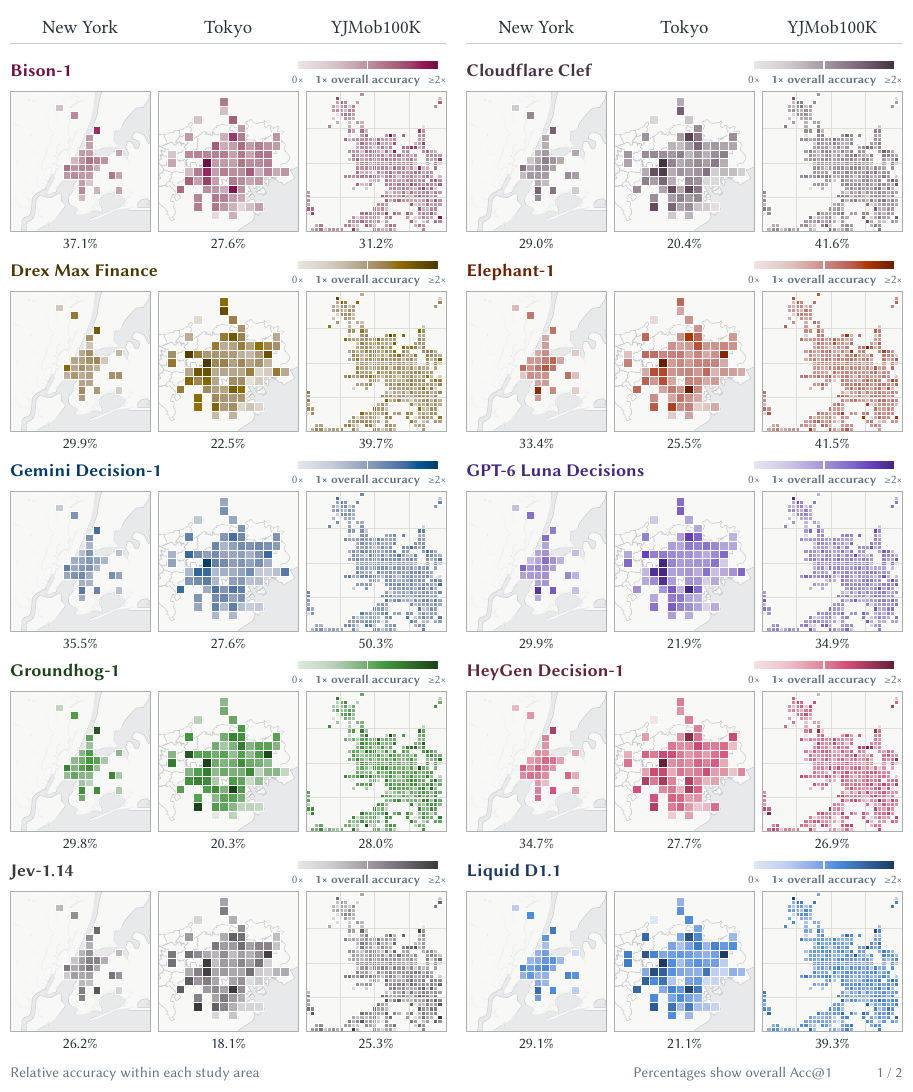}
\caption{\textbf{Spatial heterogeneity of top-1 accuracy across decision models at $K=20$ (Part 1 of 2).}
Each grid cell shows the ratio between local Acc@1 (for decisions whose observed destination falls in that cell) and the model's overall cohort Acc@1 across New York, Tokyo, and YJMob100K. Values above $1\times$ indicate areas where predictions exceed the city-wide average; values below $1\times$ indicate harder areas.}
\label{fig:spatial-atlas}
\end{figure}

Figure~\ref{fig:spatial-atlas} maps the spatial heterogeneity of top-1 accuracy (expressed as the ratio between local cell Acc@1 and city-wide cohort Acc@1) across New York, Tokyo, and YJMob100K for all evaluated decision models. Across models, predictability varies substantially by neighbourhood—with higher relative accuracy in residential and inner-suburban zones and lower accuracy in dense commercial hubs and waterfront areas—illustrating that aggregate benchmark scores mask pronounced geographic structure.

\begin{figure}[p]
\centering
\includegraphics[page=2,width=0.8\linewidth]{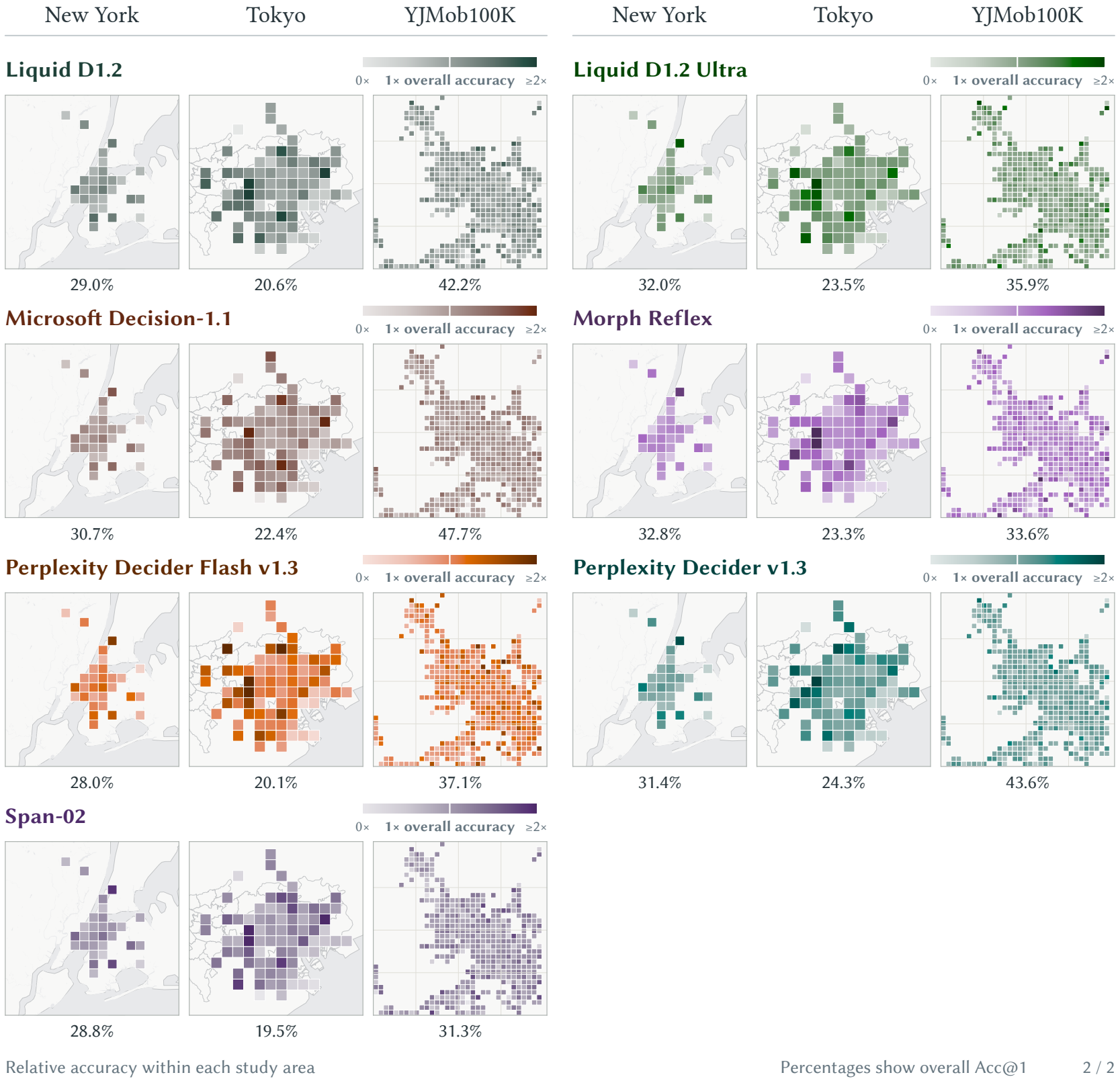}
\caption{\textbf{Spatial heterogeneity of top-1 accuracy across decision models at $K=20$ (Part 2 of 2).}
Continuation of Figure~\ref{fig:spatial-atlas} for the remaining decision models.}
\end{figure}

\end{document}